\documentclass[10pt,twocolumn]{bytedance_seed}

\usepackage{inconsolata}
\usepackage{enumitem}
\usepackage{xspace}
\tcbuselibrary{breakable}

\newtcolorbox{visprompt}[1]{
  breakable,
  title after break={#1 (continued)},
  colback=black!2,
  colframe=seedblue!55!black,
  boxrule=0.45pt,
  arc=1.2mm,
  left=5pt,
  right=5pt,
  top=4pt,
  bottom=4pt,
  title={#1},
  colbacktitle=seedsoft,
  coltitle=seeddark,
  fonttitle=\small\sffamily\bfseries,
  fontupper=\small,
  before skip=6pt,
  after skip=6pt
}

\newtcolorbox{forgetakeaway}[1]{
  enhanced,
  colback=seedsoft,
  colframe=seedblue!70,
  boxrule=0.5pt,
  leftrule=2.4pt,
  arc=1.4mm,
  left=6pt,
  right=6pt,
  top=4.5pt,
  bottom=4.5pt,
  title={#1},
  colbacktitle=seedsoft,
  coltitle=seedblue,
  fonttitle=\small\sffamily\bfseries,
  fontupper=\small,
  before skip=5pt,
  after skip=6pt
}

\newcommand{\visinput}[1]{\textcolor{blue!65!black}{\texttt{\{#1\}}}}

\makeatletter
\AtBeginDocument{\providecommand{\theHALG@line}{}%
 \renewcommand{\theHALG@line}{\thealgorithm.\arabic{ALG@line}}}
\newcommand{\insertreporttoc}{%
  \onecolumn
  \reporttocpage
  \twocolumn
}
\makeatother

\newcommand{\sys}{PlayForge\xspace}
\newcommand{\playroute}{PlayRoute\xspace}
\newcommand{\rewire}{ReWire\xspace}
\newcommand{\method}{ReWire\xspace}

\setlist[itemize]{leftmargin=*,itemsep=2pt,topsep=3pt}
\title{PlayForge: Test-Time Training of Multimodal Agents for Game Creation}

\author[1,*]{Zheng Zhang}
\author[1,*]{Qi Chai}

\author[1,4]{Yibo Gu}
\author[3]{Yezhang Huang}
\author[1,2]{Lu Yang}
\author[2]{Zixun Sun}
\author[1,\dagger]{Hao Wang}

\affiliation[1]{The Hong Kong University of Science and Technology (Guangzhou)}
\affiliation[2]{Tencent}
\affiliation[3]{Shenzhen University}
\affiliation[4]{Nanjing University}

\contribution[*]{Equal contribution}
\contribution[\dagger]{Corresponding author}

\projectpage{https://3dagentworld.github.io/PlayForge/}

\abstract{%
Large language model (LLM) agents have shown strong potential in automated game creation. However, existing methods mostly rely on prompt-driven multi-agent pipelines with frozen visual perception and fixed review orders, or static policies trained only before deployment. On an unseen game, even frontier coding loops struggle to locate brief visual bugs in long playtest videos without burning massive token budgets, and often break working features during blind multi-round repair. To overcome these limitations, we present \sys, an online test-time training framework for game creation across 2D and 3D environments. Starting from a play-guided initial build, \playroute performs online MoE router training on a lightweight 3B-active local selector, updating only 0.06\% gating weights from agent inspection traces to extract diagnostic frames. \rewire then performs replay-rewarded topology optimization over a learnable attributed review graph, adapting modality connections, preservation directives, and local Python tools without feature regression. Extensive experiments across GameCraft-Bench, retrieval logs, multiple LLM backbones, and 3D tasks with GPT-6.2-Astra show that \sys surpasses multi-round unguided coding baselines within a single verification pass while cutting acceptance verification tokens by 27.5\% and multimodal verification traffic by 20.3\%.%
}

\teaser{%
  \begin{minipage}{\textwidth}
    \centering
    \includegraphics[width=0.90\textwidth]{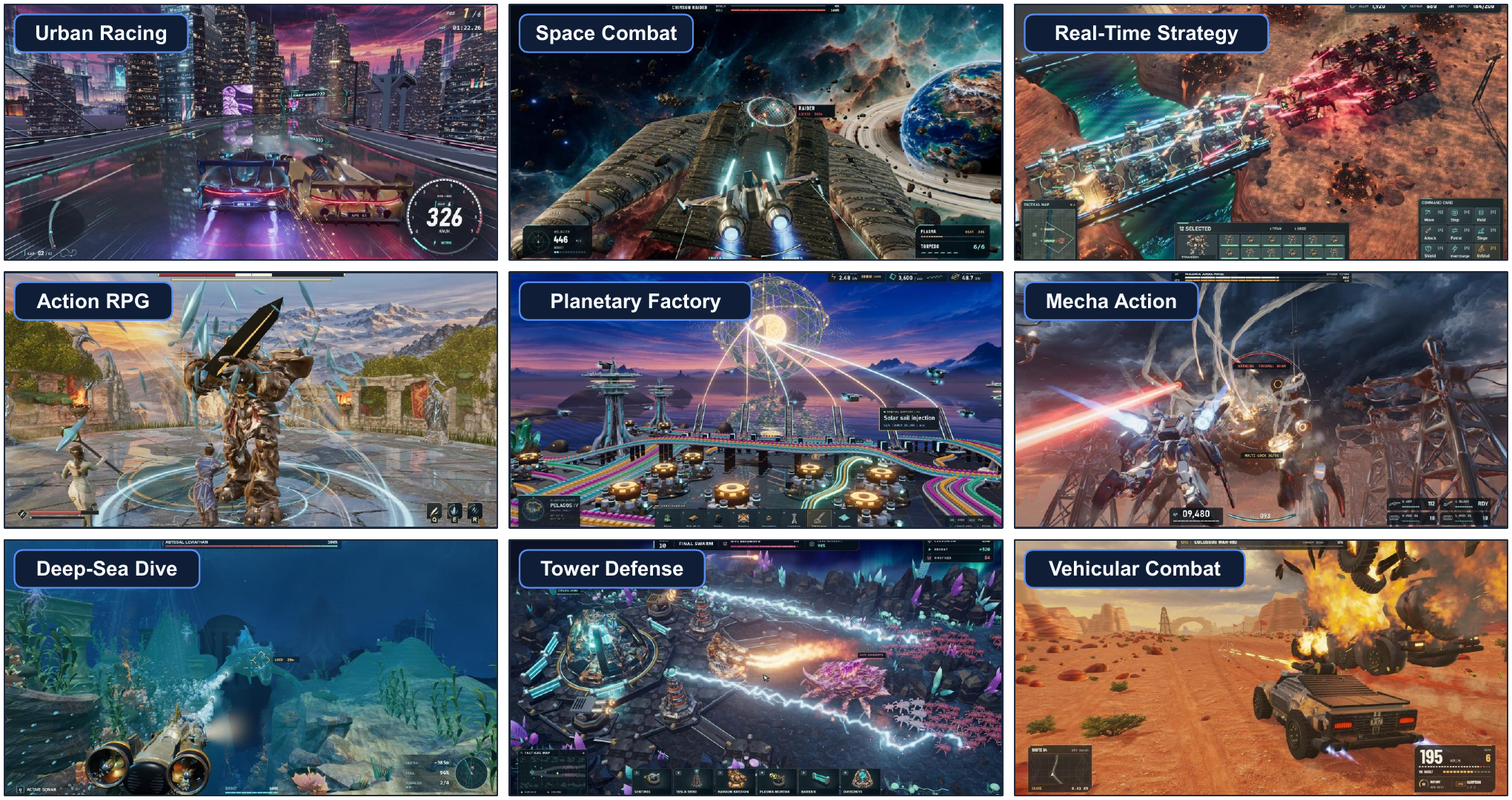}\par
    \vspace{0.8mm}
    \captionsetup{type=figure}
    \caption{\textbf{Representative interactive games built and refined by \sys.} Spanning nine distinct 3D genres from urban racing, space combat, and real-time strategy to planetary factory simulation and vehicular combat, \sys couples generative asset synthesis with online test-time training to deliver responsive gameplay, coherent spatial layouts, and clear user interfaces.}
    \label{fig:teaser}
  \end{minipage}%
}

\begin{document}
\maketitle

\insertreporttoc

\section{Introduction}
\label{sec:intro}

Large language model (LLM) agents have achieved strong results in repository-level software repair~\cite{sweagent,codeact}, front-end webpage synthesis~\cite{design2code}, and computer control~\cite{osworld,visualwebarena} benchmarks. Most coding agents verify their edits through unit tests or compiler error logs~\cite{swebench} recorded in plain text. Interactive video games~\cite{gamedevbench,gamecraft} are far harder to build and verify from text alone. Game rules, player inputs, spatial layouts, and interface cues must operate together in real time, and many severe defects trigger no runtime exceptions at all.

Recent game creation systems such as GCA~\cite{gca}, RGC~\cite{rgc}, and HoH~\cite{hoh} address this gap by coupling code generation with closed-loop playtesting~\cite{play2code}, yet rely on prompt-driven pipelines whose visual selectors and review workflows remain frozen during execution. Meanwhile, offline training methods such as AFlow~\cite{aflow} and RSIGame~\cite{rsigame} optimize static policies on prior task splits before deployment. Deploying prompt-only harnesses or static pre-trained policies on a brand-new game exposes two coupled bottlenecks during test-time verification and repair.

The first bottleneck lies in learning to extract compact visual evidence from long playtest streams. A closed-loop playtest session can span over twenty minutes of recordings dominated by idle navigation, whereas a decisive fault occupies a brief window. For example, to verify whether a sword strike reduced an enemy's health, an agent must compare the health bar right before and after contact. Uniform frame sampling easily misses the brief hit, while packing dozens of thumbnails into one prompt blurs small interface text and inflates token costs. When the agent inspects the same game again after a code edit, event timestamps shift, yet the same interface widgets recur and offer rich behavioral signals for training the selector online.

\begin{figure}[t]
  \centering
  \includegraphics[width=\linewidth]{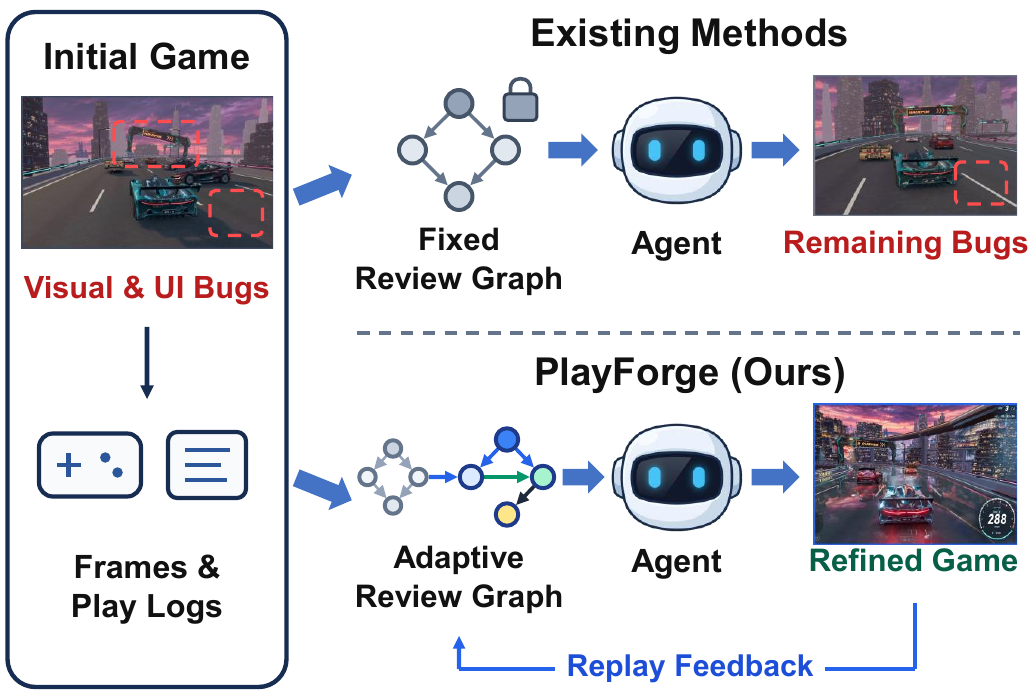}
  \caption{\textbf{Limitations of static prompt-only verification.} Fixed pipelines keep frame sampling and review graphs frozen across rounds, leaving visual and spatial bugs unresolved. \sys trains visual routing weights and optimizes review graph topologies online from live playtest feedback.}
  \label{fig:motivation}
\end{figure}

The second bottleneck lies in optimizing multimodal review and iterative repair without regressions. Even when relevant frames and play logs are available, different failures demand different review structures. Checking rendered frames alongside input traces helps confirm whether a racing crash occurred despite weak visual effects, whereas checking runtime logs before progression logic is more effective when a strategy game freezes mid-turn. As shown in \cref{fig:motivation}, a prompt-only fixed review order cannot learn when an edit fails or breaks an earlier feature, while offline pre-training cannot tailor the diagnostic graph to an unseen game during gameplay.

To address both challenges in a unified architecture, we present \sys, a test-time training framework for multimodal game creation. \sys begins with play-guided world construction, coordinating design, coding, and input-probed playtesting alongside an automated 3D asset and shader pipeline to produce a playable starting game. Moving beyond static prompting, \sys treats each game task as an isolated online training episode, training both perceptual frame routing and multi-agent review workflows directly from closed-loop gameplay feedback.

For online router training, \playroute pairs the coding agent with a local 3B-active sparse mixture-of-experts (MoE) selector~\cite{r2t2} and updates its internal routing gates online during diagnostic frame selection. Matched to each query, \playroute scores single frames for interface details, ordered frame pairs for state transitions, or timeline strata for episode overviews while filtering near-duplicate frames. As inspections proceed on the same game, \playroute converts the coding agent's natural follow-up actions, including regional zoom-ins, requests for omitted timestamps, and frame citations in repair plans, into preference pairs. Using gradient updates under a calibrated ranking objective and trust-region constraint, it trains only the selector's router gates (0.06\% of parameters) and resets all weights when the task finishes.

For review topology optimization, \rewire formulates multimodal verification and repair as a learnable attributed directed acyclic graph~\cite{gptswarm} paired with local harness synthesis. Directed edges decide whether each reviewer inspects the raw evidence packet or upstream reports, while node instructions specify target bugs to examine and verified working features to preserve. Guided by bias-controlled replay rewards across two initial trials, a Reviser optimizes both graph connections and node instructions while a Harness Editor synthesizes tailored prompts and local Python inspection tools, advancing recursively only from verified game versions.

We evaluate \sys on GameCraft-Bench~\cite{gamecraft}, diagnostic retrieval and chronological replay benchmarks, multiple foundation LLM backbones, and additional 3D game creation tasks. With a 3B-active local selector training only 0.06\% router gates, a single verification pass of \playroute surpasses three rounds of unguided agentic self-refinement while cutting acceptance verification tokens by 27.5\% and multimodal verification traffic by 20.3\%. Coupled with \rewire, replay-rewarded topology optimization consistently outperforms multi-agent baselines across DeepSeek and Qwen backbones under cross-judge evaluation, and offloads heavy video inspection when scaling with frontier coding models such as GPT-6.2-Astra to resolve silent spatial defects in 3D games across diverse genres (\cref{fig:teaser}).

Our main contributions are summarized as follows:
\begin{itemize}
  \item We introduce \sys, a game creation framework that combines play-guided world construction, automated 3D asset generation, and task-local online test-time training to replace costly brute-force refinement loops.
  \item We propose \playroute for online MoE router training, updating 0.06\% gating weights on a 3B-active local selector from agent inspection traces alongside view-matched scoring and duplicate filtering to cut acceptance verification tokens by 27.5\%.
  \item We design \rewire for replay-rewarded topology optimization, adapting attributed review graph connections, focus and preservation instructions, and local Python helper tools under dual-order gameplay replay rewards with zero feature regression.
  \item Experiments across GameCraft-Bench, diagnostic retrieval logs, multiple LLM backbones, and 3D game creation tasks show that lightweight router training and topology optimization surpass multi-round unguided coding baselines with substantially lower token overhead.
\end{itemize}

\section{Related Work}
\label{sec:related}

\subsection{Game Creation Agents}
While early game research with LLMs focused on playing existing social deduction~\cite{dvm,multimind,stackelberg,camwolf} and open-world~\cite{vistawise,causalmace} environments, recent work turns toward building playable games directly from natural language descriptions. Early pipelines synthesize rules and scripts through interactive dialogue~\cite{chatge} or card-game prototyping~\cite{cardiverse}, often paired with virtual playtesters~\cite{meeplelm,evalgames} to assess player experience. Dedicated benchmarks including GameDevBench~\cite{gamedevbench}, GameCraft-Bench~\cite{gamecraft}, and V-GameGym~\cite{vgamegym} evaluate game construction inside real engines where visual feedback and playability emerge only during execution.

To refine complex games across stages, prompt-driven harnesses such as GCA~\cite{gca}, RGC~\cite{rgc}, and HoH~\cite{hoh} coordinate planning, coding, and isolated playtesting~\cite{play2code} under fixed role protocols, while OpenGame~\cite{opengame} and PREFER~\cite{prefer} incorporate domain coding skills or player experience dimensions. Other studies apply offline reinforcement learning with gameplay or aesthetic rewards~\cite{codealive,codeaesthetics} or curate offline trajectories in RSIGame~\cite{rsigame} before deployment. In contrast, \sys performs online test-time training directly on live gameplay signals, coupling gradient-trained visual evidence routing with reward-optimized multimodal review graphs across 2D and 3D asset pipelines~\cite{birefnet,hunyuan3d2,unirig} and custom shaders.

\subsection{Video Evidence Selection}
Long playtest recordings motivate filtering redundant frames before multimodal reasoning under a limited visual context budget. Training-free selectors optimize frame subsets for an individual query by balancing relevance and temporal coverage in AKS~\cite{aks}, allocating multi-resolution visual tokens in Q-Frame~\cite{qframe}, or routing global and localized questions to distinct sampling rules in DIG~\cite{dig} on general video benchmarks. Multi-step video agents such as VideoTree~\cite{videotree} and VCA~\cite{vca} further explore hierarchical segments across sequential reasoning steps to answer a single question.

However, iterative software verification differs fundamentally from single-query video question answering. Across development and repair passes on the same game, the coding agent issues a sequence of diagnostic queries over evolving playtest recordings where interface layouts and visual indicators recur even as event timestamps shift. Rather than relying on static heuristics in isolation, \playroute matches candidate views to diagnostic intent and trains lightweight MoE router gates online from behavioral traces across sequential checks of the active game.

\begin{figure*}[t]
  \centering
  \includegraphics[width=\textwidth]{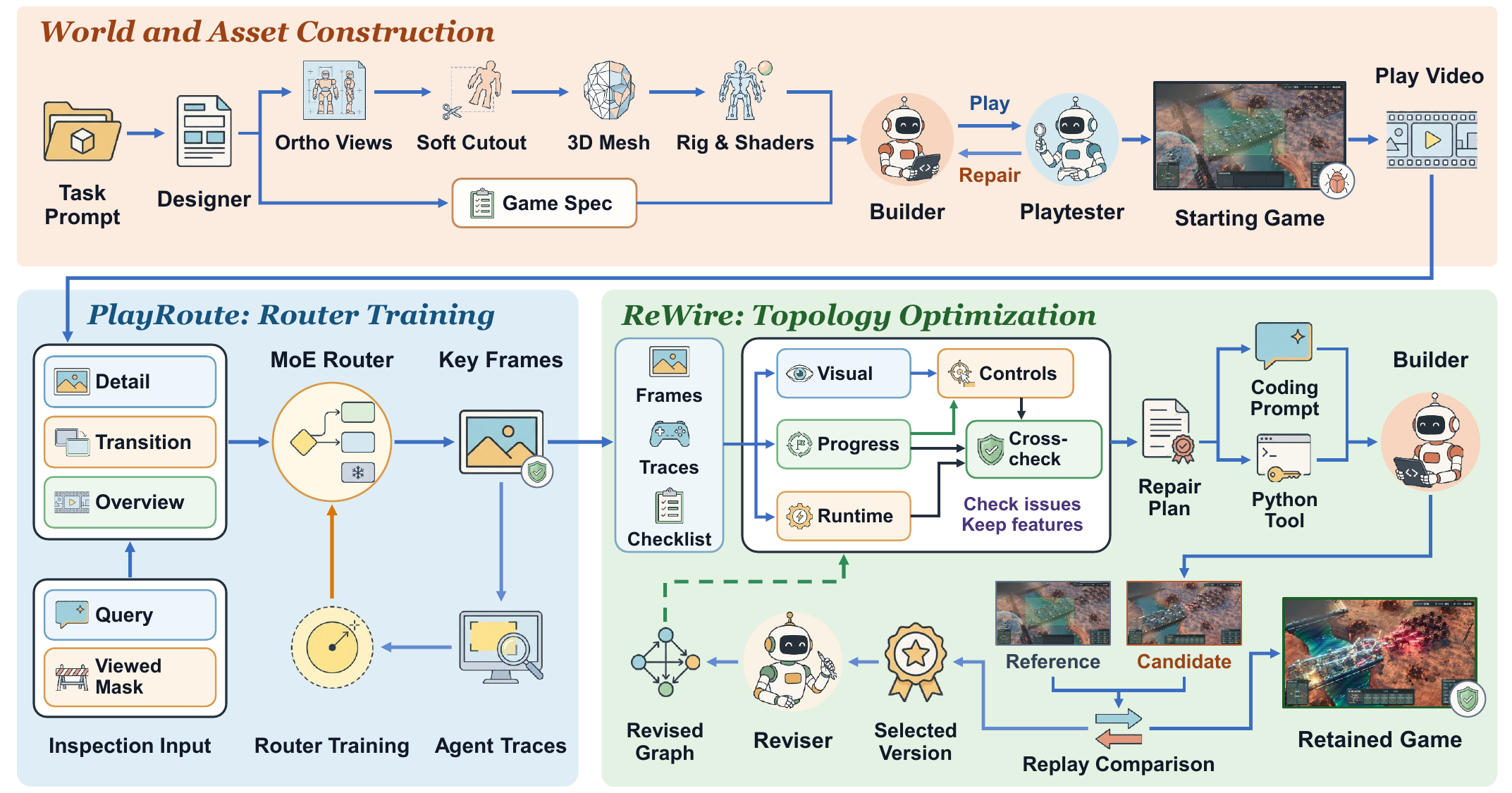}
  \caption{\textbf{The overall test-time training architecture of \sys.} First, the Designer, Builder, and Playtester combine the task prompt with 2D or generated 3D assets to produce a playable starting game and playtest video. \playroute then scores view-matched frame candidates and trains lightweight MoE router weights online from agent traces to extract compact key frames. Finally, \rewire routes multimodal evidence across a learnable review graph to synthesize coding prompts and Python tools, using replay rewards to optimize the review graph for the selected version.}
  \label{fig:playforge-pipeline}
\end{figure*}

\subsection{Agentic Workflow Optimization}
General software agents~\cite{react,codeact,sweagent} couple language reasoning with executable tool actions on repository benchmarks~\cite{swebench}, while multi-agent frameworks~\cite{autogen,metagpt} assign collaborative roles across turns. Iterative refinement methods use verbal reflection~\cite{selfrefine,reflexion} or context and strategy libraries~\cite{ace,genesis} to improve performance from past trials. Automated design systems~\cite{adas,hgm} including AFlow~\cite{aflow} and HarnessPro~\cite{harnesspro} search over prompts, workflows, and helper tools on held-out validation splits before deployment.

Recent graph-based methods model multi-agent systems as directed topologies and train node prompts~\cite{gptswarm}, communication pruning~\cite{agentprune}, or query-conditioned subgraphs~\cite{maas,masgpt,heterodesigner} offline. Subsequent approaches explore structural workflow merging~\cite{fusionflow}, dynamic step scheduling~\cite{llmascheduler}, or reinforcement learning controllers~\cite{raas} such as AgentConductor~\cite{agentconductor} and FlowMAS~\cite{flowmas} to generate execution graphs. Because offline controllers freeze their policy before deployment or compress execution outcomes into coarse scalar scores, they struggle when two failed repairs share similar scores for different broken features. \rewire instead optimizes both graph edges and node preservation targets online under detailed per-requirement replay rewards.

\subsection{Test-Time Training}
Test-time training updates model parameters during deployment without labeled test splits. Self-supervised test-time training~\cite{ttt} and visual adaptation methods~\cite{tent,eata} perform gradient updates on internal representations via auxiliary or entropy objectives on each test instance. Extending online learning to visual software benchmarks~\cite{swemultimodal} and interactive agents, recent frameworks optimize critique policies~\cite{cure}, runtime configurations~\cite{evotest}, hierarchical action corrections~\cite{recapa}, or episodic rule memories~\cite{evolvenav} from live execution feedback.

Within sparse MoE architectures, lightweight router gates govern which experts process each token. Router-Tuning~\cite{routertuning} trains routing layers on labeled offline data for dynamic depth, while counterfactual analysis~\cite{misrouted} shows that updating even a single router layer on frozen experts can substantially shift reasoning accuracy. At test time, R2-T2~\cite{r2t2} re-routes multimodal MoE representations by retrieving neighbors from an external bank of labeled examples. Rather than requiring external labeled banks, \sys unifies gradient-based MoE router training from implicit agent actions in \playroute with replay-rewarded graph topology optimization~\cite{llmjudge} in \rewire.

\section{System Overview}
\label{sec:overview}

\subsection{Training Architecture}
As illustrated in \cref{fig:playforge-pipeline}, \sys unifies world construction, diagnostic visual perception, and multi-agent repair orchestration into a closed-loop test-time training pipeline. Rather than relying on a frozen prompt-only harness, \sys treats each independent game creation task as an isolated online training episode driven by build logs, playtest videos, and gameplay replay rewards, resetting all trained router weights and graph states before the next task begins.

\begin{table*}[t]
\centering\small
\setlength{\tabcolsep}{5pt}
\begin{tabular*}{\textwidth}{@{\extracolsep{\fill}}p{0.23\textwidth}p{0.24\textwidth}p{0.20\textwidth}p{0.25\textwidth}@{}}
\toprule
Pipeline stage & Core responsibility & Trainable representation & Online training signal and guard \\
\midrule
World Construction (Stage I) & Spec, 2D/3D assets, starting game & In-context project files & Input probe and initial playtest check \\
\playroute: Router Training (Stage II) & Online MoE routing for frame selection & Local MoE router gates (0.06\%) & Calibrated preference loss and trust region \\
\rewire: Topology Optimization (Stage III) & Graph-routed multimodal repair & Review graph topology and tools & Dual-order replay reward with zero feature loss \\
\bottomrule
\end{tabular*}
\caption{\textbf{Overview of the three stages in \sys.} Both \playroute and \rewire perform online test-time training strictly within each game task and reset all task-local states before the next task begins.}
\label{tab:system-scopes}
\end{table*}

\cref{tab:system-scopes} summarizes how the three stages of \sys divide responsibilities across the development lifecycle. Stage I builds an initial executable game and records closed-loop gameplay trajectories alongside source code and build logs. Because raw playtest recordings are too long and redundant for direct multi-image prompting, Stage II uses \playroute to extract a compact, chronologically ordered set of diagnostic frames tailored to each verification query while training its internal MoE routers online across sequential checks of the same game.

Once visual frames, input traces, source excerpts, and requirement checklists are assembled into a multimodal evidence packet, Stage III uses \rewire to coordinate iterative diagnosis and repair. Rather than relying on a fixed sequence of critics, \rewire routes the evidence packet across a learnable graph of specialized reviewers, generates a focused repair plan and local Python inspection tools, and optimizes graph connections and node directives under dual-order gameplay replay rewards without breaking working mechanics.

\subsection{Play-Guided Construction}
\label{sec:construction}
On complex interactive tasks, direct one-pass code generation frequently produces projects that fail to launch, ignore player controls, or omit core progression loops. \sys addresses this during Stage I by coordinating three roles: a \textbf{Designer}, a \textbf{Builder}, and an independent \textbf{Reviewer} paired with an automated input probe. Given the public task prompt, the Designer first writes a concise game specification defining the core gameplay loop, control bindings, state transitions, and visual feedback targets.

Guided by this specification, the Builder implements the executable project and supplies deterministic input traces that exercise the requested mechanics. An input probe verifies active control bindings before replaying closed-loop episodes to record gameplay video streams, rendered frames, and runtime logs. The independent Reviewer inspects these playtest records against the specification to flag missing mechanics, broken interactions, or unreadable user interfaces.

The Builder applies this feedback within the initial coding session until basic acceptance checks pass or the construction repair budget ends. We retain the resulting project as the starting game. From the public task prompt, \sys also derives a task-specific checklist of player-visible requirements without accessing private evaluation rubrics. This checklist anchors both downstream visual inspections and per-requirement replay comparisons.

\begin{figure*}[t]
  \centering
  \includegraphics[width=0.95\textwidth]{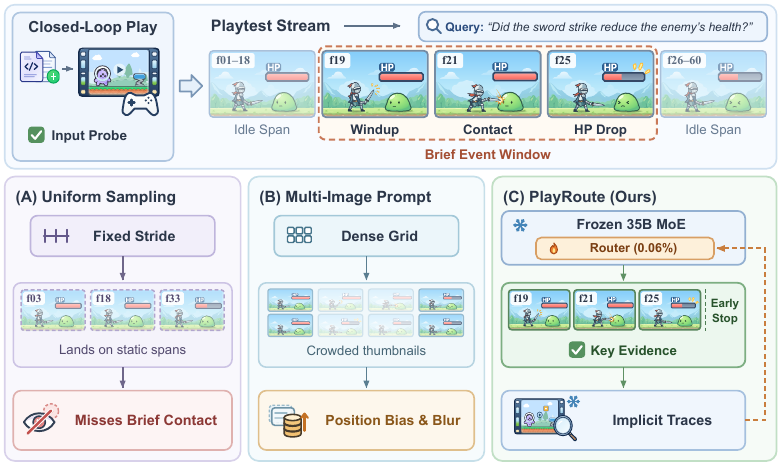}
  \caption{\textbf{Comparison of visual evidence selection strategies on a closed-loop playtest stream.} Long idle navigation spans surround a brief combat contact window. (A) Uniform sampling lands on static spans and misses the hit event. (B) Multi-image grid prompting packs crowded thumbnails into one context, causing text blur and position bias. (C) \playroute scores view-matched candidates on a frozen sparse MoE backbone to return compact evidence and trains 0.06\% internal router weights online from completed inspection actions within the task.}
  \label{fig:pr-overview}
\end{figure*}

\subsection{3D Asset Pipeline}
\label{sec:3d-pipeline}
Standard 2D benchmarks provide shared sprite and audio packs, whereas 3D game creation requires synthesizing custom geometry, skeletal animations, and surface materials that match each game's world design. To extend Stage I beyond static 2D libraries, \sys equips the construction process with an automated 3D asset and shader production pipeline that turns text descriptions of characters, vehicles, buildings, and terrain props into engine-ready assets.

For each required 3D object, GPT-Image first generates standard orthographic reference sheets with clean silhouettes and neutral studio lighting. RMBG-2.0~\cite{birefnet} then performs soft-edge background removal and boundary color spill cleanup so foreground contours carry no backdrop tint into 3D reconstruction. Hunyuan3D-2~\cite{hunyuan3d2} converts the cleaned reference views into raw 3D geometry, strips baked directional shadows through delighting, and synthesizes consistent surface textures.

To support animated characters and creatures without manual modeling, UniRig~\cite{unirig} automatically predicts skeleton hierarchies and vertex skinning weights directly on the reconstructed meshes. Blender 4.2 then executes headless scripts for automated polygon reduction and texture map baking so complex scenes maintain real-time frame rates during playtesting. Finally, the Builder integrates these optimized assets into the game engine alongside custom GLSL volumetric rendering and physically based rendering (PBR) shaders, which downstream \rewire rounds further refine from rendered gameplay feedback.

\section{PlayRoute: Router Training}
\label{sec:playroute}

\subsection{Sequential Inspection}
\label{sec:pr-formulation}
During development and iterative repair, a coding agent repeatedly queries closed-loop playtest recordings to check whether rendered runtime behavior matches the game specification. As shown in \cref{fig:pr-overview}, raw playtest videos often span over twenty minutes while decisive visual events last less than a second. Feeding full frame sequences directly to a multimodal model exceeds visual token budgets, blurs small interface text, and lowers localization accuracy.

\begin{figure*}[t]
  \centering
  \includegraphics[width=0.95\textwidth]{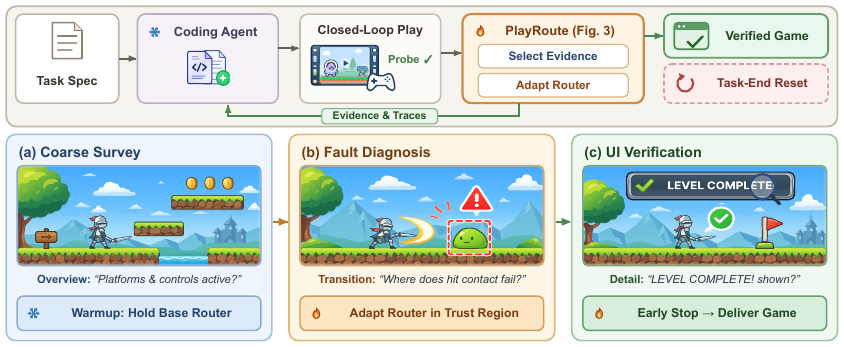}
  \caption{\textbf{Sequential within-task router training horizon in \playroute.} Top: closed-loop game verification cycle. Bottom: across sequential inspections of the same game, (a) router weights remain fixed at their base initialization during warmup while behavioral preferences accumulate, (b) calibrated gradient updates train expert routing inside a trust region for later checks of the same game, and (c) task completion restores the base router weights and clears all buffers.}
  \label{fig:pr-horizon}
\end{figure*}

\cref{fig:pr-horizon} illustrates how \playroute treats visual verification as an online sequence within each game task. Raw playtest recordings contain far more dense frames than a single verification prompt can inspect clearly. Within a single development pass, the coding agent may ask several diagnostic questions on the same recording, edit the project code, record a fresh playtest video, and continue querying.

For each inspection, the coding agent submits a natural language diagnostic query, a target time window on the current recording, a diagnostic view type chosen from \texttt{detail}, \texttt{transition}, and \texttt{overview}, and minimum and maximum frame count bounds. The selector tracks which frames have already been shown on the current recording so repeated queries on the same video do not return duplicate images. Combining a frozen sparse MoE backbone with lightweight trainable router gates, \playroute uses the current router state to return a chronologically ordered set of frames within the requested budget.

Crucially, \playroute answers each query using the current router weights before observing how the coding agent reacts to the returned frames. Any follow-up actions the agent takes during that inspection train the preference buffer and router gates only for subsequent checks of the same game. When a code edit produces a new playtest video, \playroute clears the recording-specific viewed history while keeping the accumulated preferences and trained router weights because interface widgets and visual cues remain shared across versions of the same game. When the game task ends, \playroute restores the base router weights and empties all buffers.

\subsection{Candidate Scoring}
\label{sec:pr-scoring}
\begin{figure*}[t]
  \centering
  \includegraphics[width=0.96\textwidth]{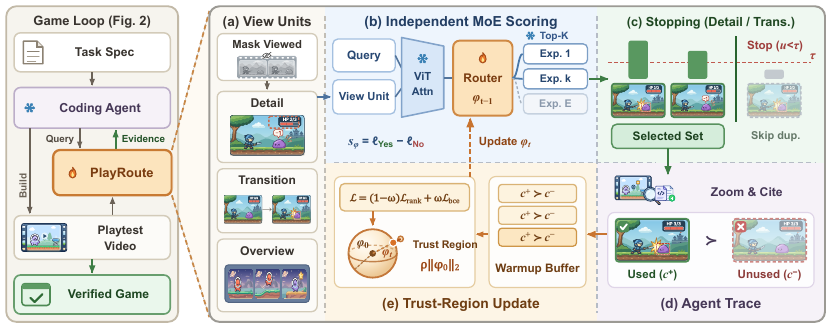}
  \caption{\textbf{Detailed workflow of a single \playroute inspection and training cycle.} (a) Previously viewed frames are masked before forming view-matched detail, transition, or overview candidates. (b) Each candidate is scored independently through frozen vision and expert blocks under the current router gates to compute verification log-odds. (c) Marginal-utility selection removes near-duplicate frames and stops early within the frame budget. (d) Follow-up agent actions yield positive and hard-negative pairs. (e) After warmup, gradient steps train the router gates inside a trust region around the base initialization.}
  \label{fig:pr-method}
\end{figure*}

As shown in \cref{fig:pr-method}(a), different verification questions require different visual structures. Checking interface text legibility or panel alignment requires a single sharp frame. Verifying whether a player command or attack changed the game state requires comparing the scene right before and after the action. Assessing overall stage progression requires broad coverage across the requested timeline.

Within the requested time window, \playroute first masks previously viewed frames and prescreens the remaining stream into a bounded candidate pool. Prescreening combines uniform time anchors with local peaks in regional pixel motion and thumbnail novelty so brief interface popups are preserved alongside steady gameplay. Matched to the requested view, \playroute constructs candidate units as follows:
\begin{itemize}
  \item \textbf{Detail view} forms single-frame candidates to inspect fine interface text, layout boundaries, or static scene states.
  \item \textbf{Transition view} forms ordered before-and-after frame pairs coupling each target frame with an earlier reference frame to expose state changes during scoring.
  \item \textbf{Overview view} forms single-frame candidates across the interval to support stratified timeline sampling.
\end{itemize}

Rather than placing all candidates into one crowded multi-image prompt, \playroute scores each candidate independently on the local sparse MoE selector under frozen backbone layers and current router parameters $\phi$ (\cref{fig:pr-method}(b)). Given a binary Yes or No verification prompt for diagnostic query $q$ and candidate $c$, the selector computes final-token verification log-odds:
\begin{equation}
  s_\phi(q, c) = \ell_{\text{Yes}}(q, c) - \ell_{\text{No}}(q, c),
  \label{eq:pr-logodds}
\end{equation}
where $\ell_{\text{Yes}}$ and $\ell_{\text{No}}$ denote the output logits for \texttt{Yes} and \texttt{No}. Independent scoring preserves native image resolution for small interface text and removes cross-thumbnail position bias.

\subsection{Redundancy Suppression}
\label{sec:pr-stopping}
Selecting the top-scoring candidates directly wastes visual budget because consecutive frames around an event often show nearly identical dialog boxes or character poses. Moreover, transition candidates are scored as frame pairs whereas the delivery budget limits the total number of returned images. To measure visual overlap between any two target frames, we compute an exponential decay similarity score from root-mean-square pixel differences on downsampled RGB thumbnails.

For \textbf{overview} queries, \playroute divides the candidate pool into equal time strata up to the frame budget, selects within each stratum the frame that maximizes a weighted sum of normalized relevance and regional motion, and drops duplicate boundary picks. For \textbf{detail} and \textbf{transition} queries, writing $s_i = s_\phi(q, c_i)$ for the $i$-th candidate and $\bar{s}$ for the mean score across the current candidate pool, \playroute centers the scores before applying the logistic function $\sigma(\cdot)$ and pool-maximum normalization:
\begin{equation}
  \hat{p}_i = \frac{\sigma(s_i - \bar{s})}{\max_{m} \sigma(s_m - \bar{s})}.
  \label{eq:pr-norm}
\end{equation}
Starting from an empty selected set $A$, each remaining candidate receives marginal utility:
\begin{equation}
  u(i \mid A) = \hat{p}_i \bigl(1 - \lambda\, r(i, A)\bigr),
  \label{eq:pr-mmr}
\end{equation}
where $r(i, A)$ is the maximum thumbnail similarity between candidate $i$ and any already selected frame, and $\lambda$ controls redundancy suppression (\cref{fig:pr-method}(c)). Once the minimum frame count is met, candidates whose similarity exceeds a duplicate cutoff receive zero utility, and greedy selection stops early as soon as the highest remaining utility falls below threshold $\tau$ or reaches the frame cap.

Finally, \playroute delivers the chosen frames in chronological order. Detail view returns the selected target frames sorted by timestamp. Transition view prioritizes all selected target frames first and uses any remaining budget slots to attach unseen neighboring frames with clear regional motion, preserving before-and-after visual context within the frame cap.

\subsection{Router Preference Training}
\label{sec:pr-ttt}
As the coding agent inspects delivered frames and plans repairs, its routine tool actions provide implicit supervision on which visual candidates were informative (\cref{fig:pr-method}(d)). \playroute collects positive candidates from three natural agent behaviors: zooming into a region of a delivered frame, citing a delivered frame in a repair plan, or explicitly requesting timestamps inside the queried window that the selector omitted. It pairs these positives with hard negative candidates chosen from the highest-scoring candidates in the same pool that the agent ignored throughout that inspection. For instance, if a combat query returns three frames and the agent zooms into the post-hit health bar while ignoring a high-scoring title banner, the banner becomes a hard negative against the post-hit frame.

Because feedback from a single game offers a compact stream of noisy preference pairs, training full vision or language layers would easily overfit. \playroute instead keeps the vision encoder, self-attention layers, expert feed-forward networks, and output head frozen, performing gradient-based online training exclusively on the linear MoE gating matrices across layers. These gating routers account for 0.06\% of the selector's total parameters, learning how existing visual and reasoning experts combine for the current game without distorting pretrained representations.

\begin{figure*}[t]
  \centering
  \includegraphics[width=\textwidth]{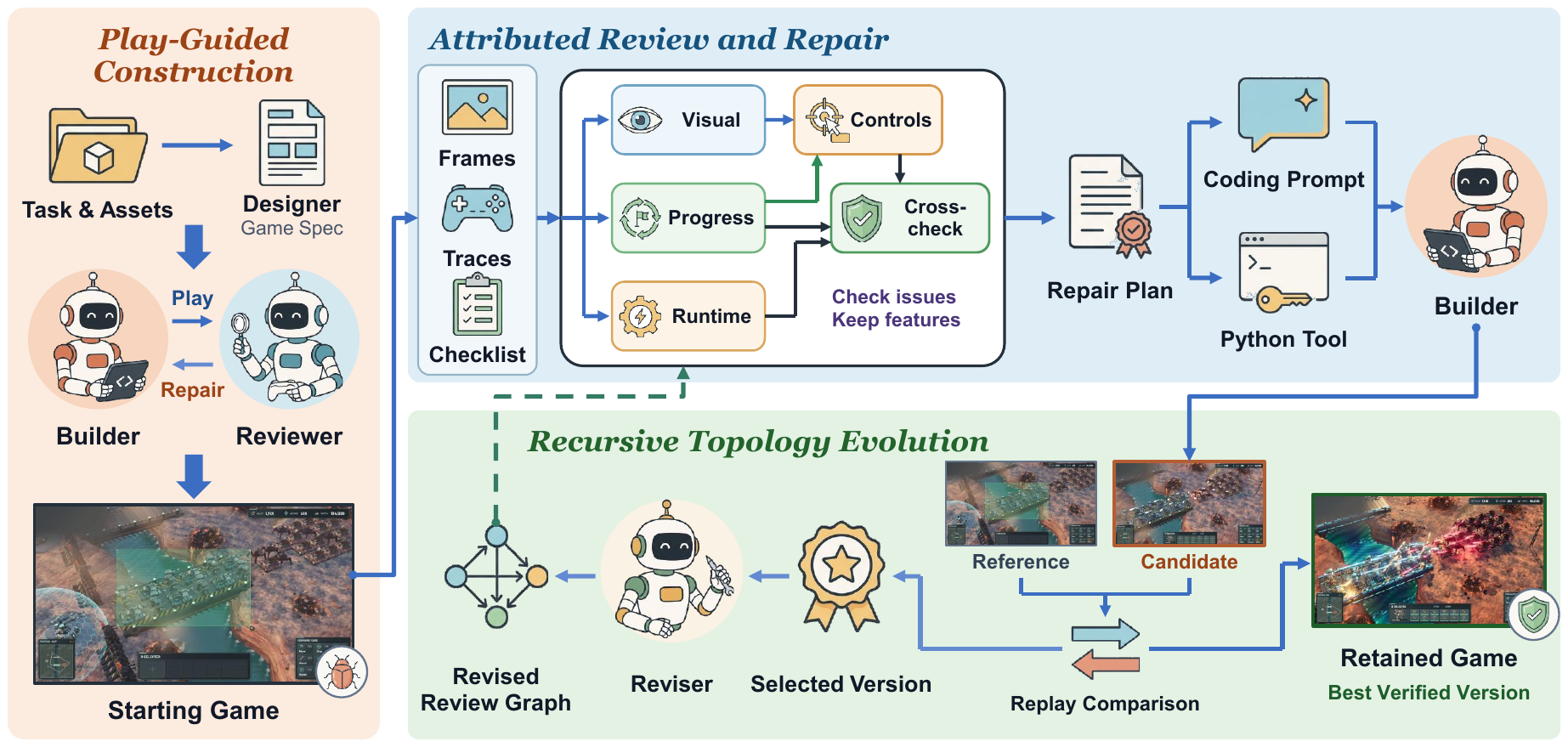}
  \caption{\textbf{Workflow-level review and repair optimization in \rewire.} Starting from a playable build and recorded play evidence, specialized reviewers inspect frames, traces, and checklists along a learnable attributed graph to synthesize a coding prompt and local Python tool for candidate repair. Gameplay replay rewards verify improvements without feature loss and guide the Reviser to optimize the review graph for the selected game version.}
  \label{fig:rewire-framework}
\end{figure*}

To prevent a single early scene from skewing expert routing, \playroute holds the router weights at their pretrained initialization $\phi_0$ during a brief warmup phase until enough valid inspections accumulate in the task buffer (\cref{fig:pr-method}(e)). Thereafter, it samples a mini-batch $\mathcal{D}$ of preference triples $(q, c^+, c^-)$ pairing a positive candidate against a hard negative on the same query, and minimizes a softplus margin ranking loss:
\begin{equation}
  \begin{aligned}
    \mathcal{L}_{\text{rank}}(\phi) = \frac{1}{|\mathcal{D}|} \sum_{(q, c^+, c^-) \in \mathcal{D}} \log\Bigl(1 + \exp\Bigl(&\frac{m - s_\phi(q, c^+)}{\beta} \\
    &+ \frac{s_\phi(q, c^-)}{\beta}\Bigr)\Bigr),
  \end{aligned}
  \label{eq:pr-rank}
\end{equation}
with target margin $m$ and temperature $\beta$. Because pairwise differences alone allow unbounded global score drift that would destabilize the early-stopping threshold, we pair ranking with a binary cross-entropy score calibration term:
\begin{equation}
  \begin{aligned}
    \mathcal{L}_{\text{bce}}(\phi) = \frac{1}{2|\mathcal{D}|}\sum_{(q, c^+, c^-) \in \mathcal{D}} \Bigl(&\log\bigl(1 + \exp(-s_\phi(q, c^+)/\beta)\bigr) \\
    + &\log\bigl(1 + \exp(s_\phi(q, c^-)/\beta)\bigr)\Bigr).
  \end{aligned}
  \label{eq:pr-bce}
\end{equation}
Combining calibrated ranking with quadratic regularization toward the base router weights gives the total router objective:
\begin{equation}
  \begin{aligned}
    \mathcal{L}_{\text{total}}(\phi) &= (1 - \omega)\mathcal{L}_{\text{rank}}(\phi) + \omega\mathcal{L}_{\text{bce}}(\phi) \\
    &\quad + \frac{\eta}{2}\|\phi - \phi_0\|_2^2,
  \end{aligned}
  \label{eq:pr-total}
\end{equation}
balanced by weights $\omega$ and $\eta$. After an optimizer step produces updated router weights $\tilde{\phi}_t$, Euclidean trust-region projection bounds relative drift around the base initialization:
\begin{equation}
  \begin{aligned}
    \phi_t \leftarrow \phi_0 &+ \min\Bigl(1,\, \frac{\rho \|\phi_0\|_2}{\|\tilde{\phi}_t - \phi_0\|_2}\Bigr) \\
    &\quad \times (\tilde{\phi}_t - \phi_0),
  \end{aligned}
  \label{eq:pr-trust}
\end{equation}
with relative trust radius $\rho$ until task completion restores the initial router weights.

\section{ReWire: Topology Optimization}
\label{sec:rewire}

\subsection{Overview}
While \playroute trains perceptual routing gates to extract diagnostic frames from playtest streams, refining complex games over multiple repair rounds also requires learning how multimodal evidence should be analyzed across coupled visual, control, progression, and runtime dimensions. As shown in \cref{fig:rewire-framework}, \rewire formulates multi-agent verification and repair as a reward-guided structural optimization process over learnable diagnostic graphs and local verification tools.

\begin{figure*}[t]
  \centering
  \includegraphics[width=\textwidth]{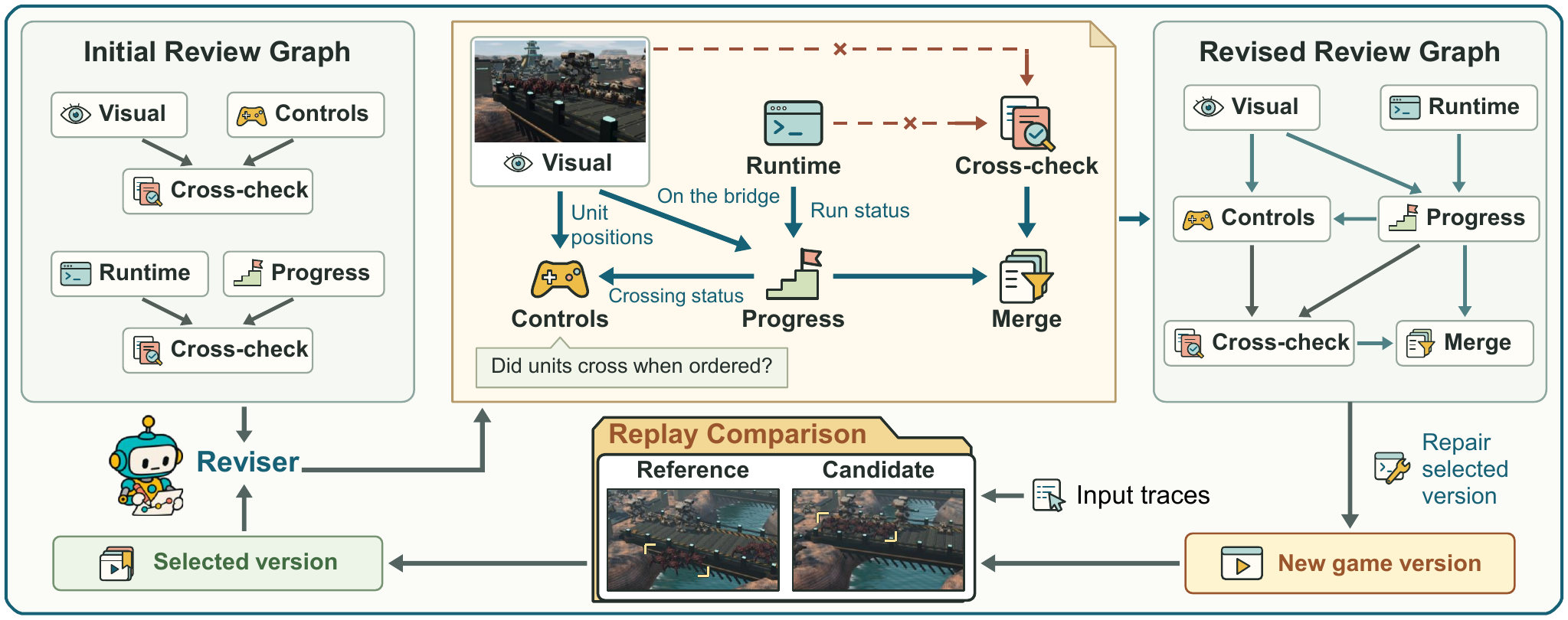}
  \caption{\textbf{Replay-rewarded review graph optimization in \rewire.} The Reviser analyzes per-requirement replay rewards from earlier trials to optimize which evidence or upstream reports each reviewer receives and which game features it examines or preserves. The Builder uses findings from the updated graph to repair the selected anchor version, retaining the new version only when dual-order replays confirm positive reward with zero broken features.}
  \label{fig:review-graph-revision}
\end{figure*}

Starting from the initial playable game and requirement checklist produced in Stage I (\cref{sec:construction}), \rewire packages rendered gameplay frames, recorded input traces, execution logs, and source code excerpts into a unified multimodal evidence packet. It routes this packet through a learnable directed graph of specialized reviewers, synthesizes a focused coding prompt and an executable Python helper tool for candidate repair, and uses dual-order gameplay replay rewards to optimize both graph connections and reviewer instructions across rounds.

\subsection{Attributed Review Graph}
\label{sec:rw-graphs}
Static review pipelines enforce a single fixed inspection order regardless of how a game fails. To support flexible multimodal evidence routing, \rewire represents the diagnostic workflow as an attributed directed acyclic graph:
\begin{equation}
  G = (V, E, \Phi),
  \label{eq:rw-graph}
\end{equation}
where $V$ is the set of all nodes in the review graph, consisting of one input root node that supplies the multimodal evidence packet together with specialized reviewer nodes drawn from the six operations in \cref{tab:operations}. Here $E$ is the set of directed edges pointing from each evidence or report source to the receiving reviewer, and $\Phi$ assigns each reviewer node tailored inspection instructions.

\begin{table}[tb]
\centering\small
\setlength{\tabcolsep}{4.5pt}
\begin{tabular}{lp{0.67\linewidth}}
\toprule
Operation & Inspection focus \\
\midrule
Visual & Scene clarity, UI layout, and visual feedback \\
Controls & Input response, object interaction, and transitions \\
Progress & Game loop states, economy, and win or loss endings \\
Runtime & Whether the project builds and input traces run without errors \\
Cross-check & Consistency checks across incoming findings \\
Merge & Removing duplicates and ranking repair targets \\
\bottomrule
\end{tabular}
\caption{\textbf{Specialized review operations in \rewire.} Each row defines a distinct diagnostic role in the attributed review graph. For example, Controls checks whether gameplay states respond accurately to recorded player commands.}
\label{tab:operations}
\end{table}

Directed connections govern the exact modality scope visible to each reviewer. A reviewer connected directly to the input root inspects the complete evidence packet including rendered gameplay frames, whereas a reviewer connected only to upstream reviewer nodes reads their structured diagnostic reports alongside the task prompt. For example, routing both Visual and Progress reports into the Controls reviewer lets it cross-reference on-screen cues and game loop states before diagnosing whether player inputs failed to register.

Generic role instructions such as ``check the controls'' offer little guidance on which defects resisted earlier edits or which working mechanics are fragile. Under $\Phi$, each reviewer node therefore carries a pair of subsets drawn from the requirement checklist, specifying priority target requirements to examine in depth alongside verified working features that passed earlier checks and must remain intact after the next repair.

\subsection{Local Harness Repair}
\label{sec:rw-harness}
Once all reviewers complete their inspections in topological order, an independent verification check compares reported defects against the reference evidence packet and discards unsupported claims. Only verified issues enter a concise repair plan specifying a single target requirement, the observed gameplay defect, concrete acceptance criteria, and the working features to preserve. Focusing each repair pass on one verified bottleneck prevents entangled edits across unrelated scripts.

Before modifying project code, a Harness Editor inspects the reference game project in read-only mode to adapt the local coding environment for that specific repair. It synthesizes a tailored coding prompt paired with at least one executable standard-library Python helper tool for automated local checks, such as auditing scene node transforms, collision layer masks, navigation bounds, or UI anchor overlaps. Using this task-local harness in a clean session, the Builder edits an isolated copy of the reference project to produce a candidate game version and records updated input traces that exercise the repaired feature.

\begin{table*}[t]
\centering\small
\setlength{\tabcolsep}{6.5pt}
\begin{tabular}{lccccc}
\toprule
Method & \makecell[c]{Core\\Mechanics $\uparrow$} & \makecell[c]{Content\\Depth $\uparrow$} & \makecell[c]{Functional\\Visuals $\uparrow$} & \makecell[c]{Art and\\Presentation $\uparrow$} & Overall $\uparrow$ \\
\midrule
RGC$^\dagger$~\cite{rgc} & 59.42 & 41.36 & 57.52 & 70.71 & 56.76 \\
GCA$^\dagger$~\cite{gca} & 78.25 & 63.17 & 61.26 & 68.82 & 67.15 \\
\midrule
Claude Code & 76.33 & 62.08 & 59.44 & 72.85 & 67.61 \\
HarnessPro~\cite{harnesspro} & 78.74 & 61.84 & 73.04 & 79.03 & 72.10 \\
Claude Code + Video & 82.53 & 64.98 & 66.73 & 77.37 & 72.23 \\
HoH~\cite{hoh} & 87.66 & 69.66 & 79.22 & 85.29 & 79.27 \\
\textbf{\playroute (Ours)} & \textbf{93.46} & \textbf{76.65} & \textbf{85.09} & \textbf{86.73} & \textbf{83.98} \\
\bottomrule
\end{tabular}
\caption{\textbf{Single-round game construction comparison on GameCraft-Bench.} All methods use DeepSeek-V4.1-Flash as the frozen coding model across all 45 tasks under a matched single-round budget. Scores range from 0 to 100, with failed builds scored as zero. Methods marked with $^\dagger$ follow the reference evaluation protocol of RGC~\cite{rgc}, whereas all remaining methods are evaluated under an identical maximum-reasoning judge.}
\label{tab:pr-main}
\end{table*}

\subsection{Replay-Rewarded Optimization}
\label{sec:rw-optimization}
To evaluate each candidate version reliably, \rewire executes dual-trace replays on an isolated copy of the candidate using both its updated input traces and the original traces from the reference version. Replaying updated traces tests newly repaired behavior, while replaying original reference traces checks backward compatibility on previously working mechanics. An LLM judge compares the candidate and reference versions across the requirement checklist $C$ under two swapped anonymous presentation orders to control position bias~\cite{llmjudge}, assigning $d_j^{(o)} \in \{1, 0, -1\}$ for improved, tied, or degraded behavior on requirement $j$ in order $o$:
\begin{equation}
  \Delta = \frac{1}{2|C|}\sum_{o=1}^{2}\sum_{j \in C} d_{j}^{(o)}.
  \label{eq:rw-change}
\end{equation}
We map $\Delta$ to a bounded scalar reward with penalties whenever the project fails to build or regresses on an existing requirement, accepting a candidate only when both presentation orders prefer it overall with $\Delta > 0$ and zero broken features.

For each task, structural optimization begins by running two complementary initial review graphs separately on the starting game. The first pairs Visual and Controls checks to probe interface clarity and input response, whereas the second pairs Progress and Runtime checks to probe game loop logic and execution stability. Among the resulting candidates that pass the replay check against the starting game, \rewire selects the highest-reward version as the recursive anchor, or retains the starting game if neither trial passes, and collects updated play evidence from the selected version.

\begin{table*}[t]
\centering\small
\setlength{\tabcolsep}{4.8pt}
\begin{tabular}{lccccccc}
\toprule
System variant & \makecell[c]{Core\\Mechanics $\uparrow$} & \makecell[c]{Content\\Depth $\uparrow$} & \makecell[c]{Functional\\Visuals $\uparrow$} & \makecell[c]{Art and\\Presentation $\uparrow$} & Overall $\uparrow$ & \makecell[c]{Total\\Tokens $\downarrow$} & \makecell[c]{Verify\\Traffic $\downarrow$} \\
\midrule
w/o Initial Planning & 90.27 & 71.65 & 80.18 & 84.16 & 80.10 & \textbf{124.9M} & -- \\
w/o Local Selector & 92.54 & 76.74 & 84.24 & 86.26 & 83.57 & 137.2M & 83.7M \\
w/o Score Calibration & 91.23 & \textbf{77.42} & 82.97 & 85.56 & 83.18 & 158.6M & -- \\
\textbf{\playroute (Ours)} & \textbf{93.46} & 76.65 & \textbf{85.09} & \textbf{86.73} & \textbf{83.98} & 127.6M & \textbf{66.7M} \\
\bottomrule
\end{tabular}
\caption{\textbf{Component ablation for \playroute across 45 GameCraft-Bench tasks.} ``Total Tokens'' reports total coding-agent call tokens per task. ``Verify Traffic'' reports wire-level multimodal verification tokens during post-playtest inspection and repair for variants sharing the same 64.9M-token build and playtest prefix. Dashes indicate runs without separate stage-level traffic logs. All variants reach 100\% build success.}
\label{tab:pr-e2e-ablation}
\end{table*}

Coarse scalar policy updates stall whenever two failed trials receive similar aggregate rewards for different broken features. As shown in \cref{fig:review-graph-revision}, \rewire instead records per-requirement replay rewards, initial graph structures, and repair plans in a structured trial history $H$, which an LLM Reviser reads together with checklist $C$ and play evidence $E^*$ from the selected version to optimize the review graph:
\begin{equation}
  G' = f_{\text{revise}}(C, E^*, H).
  \label{eq:rw-reviser}
\end{equation}
When an earlier edit improved visual styling but disrupted state transitions or controls, the Reviser inserts downstream cross-verification edges, marks fragile mechanics as features to preserve, and directs reviewers toward the remaining unmet requirements. Finally, \rewire executes the revised graph on the selected version to generate an updated local harness and a refined candidate, retaining the new candidate only if it passes the same non-regressing replay check.

\section{PlayRoute Experiments}
\label{sec:exp-playroute}

\subsection{Experimental Setup}
\label{sec:pr-setup}
To isolate online router training on long playtest recordings from multi-round coding variance, we first evaluate \playroute on GameCraft-Bench~\cite{gamecraft} under a matched single-round construction protocol. Following the balanced task suite used by HoH~\cite{hoh} and RGC~\cite{rgc}, the benchmark covers diverse 2D game genres (\cref{app:setting}). For each generated build, an automated input probe verifies active control bindings before recording multiple episodes of closed-loop playtesting.

\begin{table*}[t]
\centering\small
\setlength{\tabcolsep}{10pt}
\begin{tabular}{lcccc}
\toprule
Selection strategy & Overall Recall $\uparrow$ & Detail Recall $\uparrow$ & Overview Recall $\uparrow$ & Transition Recall $\uparrow$ \\
\midrule
Multi-Image Prompt & 0.1551 & 0.2047 & 0.1085 & 0.1145 \\
Uniform Sampling & 0.2510 & 0.3328 & 0.1385 & 0.2333 \\
Independent Top-Score & 0.2961 & -- & -- & -- \\
Single-Frame MMR & 0.2993 & \textbf{0.3940} & 0.1512 & 0.3084 \\
\textbf{\playroute Selector} & \textbf{0.3038} & \textbf{0.3940} & \textbf{0.1676} & \textbf{0.3253} \\
\bottomrule
\end{tabular}
\caption{\textbf{Ablation study on diagnostic frame retrieval.} We report recall under frozen initial router weights across 154 diagnostic queries from 35 games at an average budget of 4.93 frames per query. Dashes indicate view-agnostic top-score ranking.}
\label{tab:pr-retrieval}
\end{table*}

All single-round methods share frozen DeepSeek-V4.1-Flash as the coding agent so differences reflect visual verification and online router training. We use open-source Qwen3.6-35B-A3B as the local sparse MoE selector in \playroute, training only its internal linear router gates online while keeping all vision and expert layers frozen. We compare \playroute against single-round Claude Code, Claude Code + Video receiving the same probe-verified recordings for one revision pass, RGC~\cite{rgc}, GCA~\cite{gca}, HarnessPro~\cite{harnesspro} optimized offline on separate tasks, and HoH~\cite{hoh} under a single-round budget.

\begin{table*}[t]
\centering\small
\setlength{\tabcolsep}{5.2pt}
\begin{tabular}{lccccc}
\toprule
Online training setting & AUROC $\uparrow$ & \makecell[c]{Overall\\Recall $\uparrow$} & \makecell[c]{Trained\\Recall Gain $\uparrow$} & \makecell[c]{Early Queries\\(1 to 2) $\uparrow$} & \makecell[c]{Mid Queries\\(3 to 5) $\uparrow$} \\
\midrule
Frozen Selector & 0.5497 & 0.2875 & 0.0000 & 0.0000 & 0.0000 \\
\midrule
Residual Output Head (Warmup 1) & 0.5304 & 0.2904 & +0.0029 & $-0.0197$ & +0.0484 \\
Router Gates Only (Warmup 1) & \textbf{0.5505} & 0.2914 & +0.0038 & $-0.0446$ & +0.0474 \\
\midrule
Router Gates Only (Warmup 2) & 0.5462 & 0.3047 & +0.0211 & \textbf{+0.0281} & +0.0315 \\
\textbf{Router Gates Only (Warmup 3)} & 0.5439 & \textbf{0.3093} & \textbf{+0.0343} & 0.0000 & \textbf{+0.0652} \\
\bottomrule
\end{tabular}
\caption{\textbf{Ablation study on online test-time router training.} We evaluate chronological query replay under fixed per-query budgets across 20 multi-query games (112 post-initial queries with mixed positive and negative labels). ``Overall Recall'' averages across all 112 queries, whereas ``Trained Recall Gain'' averages recall improvements over post-warmup queries (112, 91, and 71 queries for warmup lengths of one, two, and three).}
\label{tab:pr-ttt}
\end{table*}

To evaluate frame selection and online router training independently of code edits, we also build two controlled benchmarks from recorded inspection logs. The static retrieval benchmark measures recall across diagnostic queries under fixed per-query frame budgets. The chronological replay benchmark orders sequential queries within each game by execution timestamp so every query is scored under the current router before its behavioral feedback trains the gates for later checks. Detailed benchmark statistics and hyperparameters are provided in \cref{app:playroute-details}.

\subsection{Main Results}
As shown in \cref{tab:pr-main}, \playroute achieves the highest overall score and leads on all four evaluation dimensions under a single-round budget. Without visual playtest evidence, text-only Claude Code struggles most in Functional Visuals because interface overlaps and missing visual cues trigger no runtime errors. Notably, giving Claude Code + Video direct access to the exact same closed-loop recordings brings only a modest overall gain. Long playtest videos dominated by idle navigation overwhelm unguided frame browsing and cause the coding agent to miss brief failure moments.

\begin{figure*}[t]
  \centering
  \includegraphics[width=\textwidth]{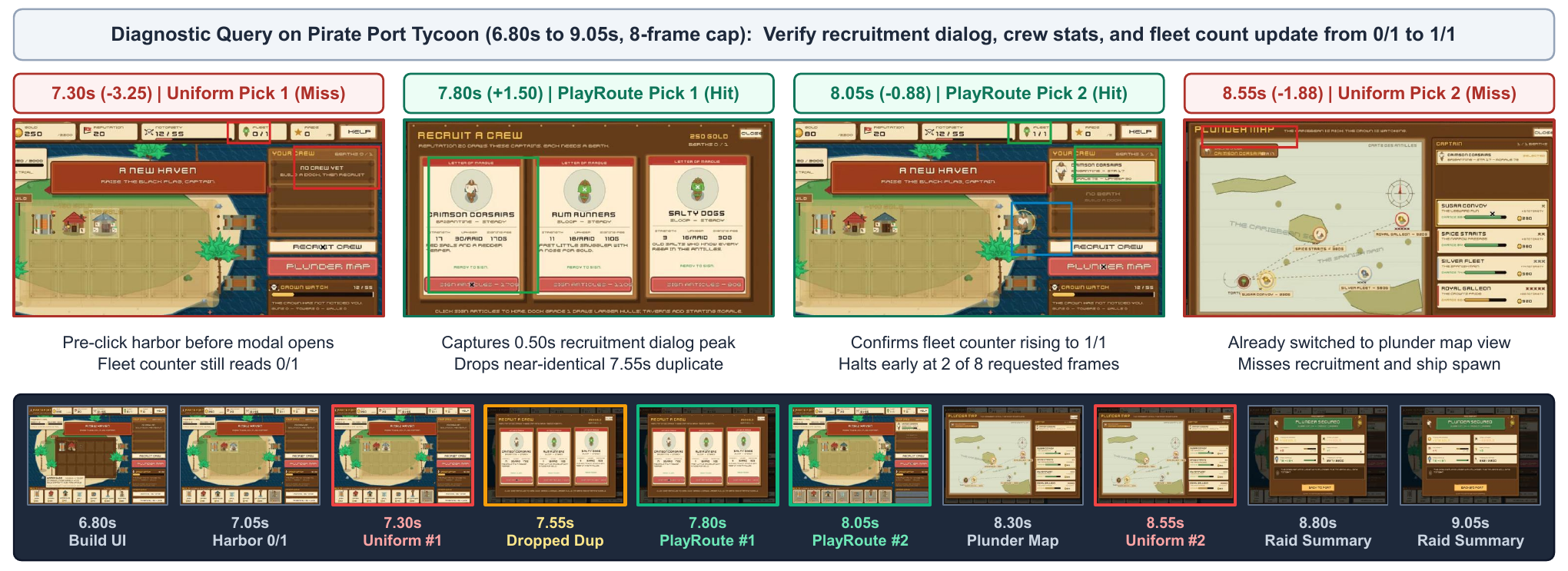}
  \caption{\textbf{Diagnostic frame selection on Pirate Port Tycoon.} Across a 2.25-second playtest window (10 frames at 4 FPS, bottom reel) under an 8-frame cap, uniform sampling (red) lands before and after the transient recruitment modal and misses the event. \playroute (green) selects the dialog peak at 7.80s, suppresses the near-identical 7.55s duplicate (amber), selects the 8.05s harbor frame confirming the fleet update from 0/1 to 1/1, and halts early at 2 frames.}
  \label{fig:pr-case}
\end{figure*}

Structured multi-role verification in single-round HoH~\cite{hoh} improves build quality across all dimensions. Under the same budget, \playroute outperforms HoH by a clear margin, with particularly strong gains in Core Mechanics, Content Depth, and Functional Visuals. Supplying view-matched visual evidence helps the coding agent tell whether a defect stems from input handling, state transitions, or HUD rendering within a single verification pass.

The component ablations in \cref{tab:pr-e2e-ablation} confirm both quality and token-efficiency benefits. Removing initial specification planning causes the sharpest drop in Content Depth because the Builder omits secondary game stages and progression rules. Starting from identical initial builds and recordings, removing the local \playroute selector in favor of direct frame browsing lowers mechanical and visual quality while consuming substantially more coding-agent tokens and multimodal verification traffic (\cref{app:playroute-details}).

\begin{table*}[t]
\centering\small
\setlength{\tabcolsep}{6pt}
\begin{tabular}{llccccc}
\toprule
Backbone & Method & \makecell[c]{Core\\Mechanics $\uparrow$} & \makecell[c]{Content\\Depth $\uparrow$} & \makecell[c]{Functional\\Visuals $\uparrow$} & \makecell[c]{Art and\\Presentation $\uparrow$} & Overall $\uparrow$ \\
\midrule
\multirow{6}{*}{\makecell[l]{DeepSeek-V4.1-\\Flash-1017}}
 & Claude Code & 89.28 & 74.41 & 73.29 & 83.59 & 79.69 \\
 & RGC~\cite{rgc} & 59.68 & 41.32 & 57.82 & 70.43 & 56.74 \\
 & GCA~\cite{gca} & 78.03 & 63.36 & 62.25 & 68.70 & 67.26 \\
 & HarnessPro~\cite{harnesspro} & 82.08 & 67.79 & 63.66 & 71.12 & 70.48 \\
 & OpenGame~\cite{opengame} & 81.65 & 63.45 & 65.86 & 79.62 & 72.20 \\
 & \textbf{\method (Ours)} & \textbf{92.97} & \textbf{76.84} & \textbf{80.09} & \textbf{87.13} & \textbf{83.35} \\
\midrule
\multirow{6}{*}{Qwen3.8-max}
 & Claude Code & 77.36 & 63.66 & 61.88 & 71.31 & 68.13 \\
 & RGC~\cite{rgc} & 52.87 & 30.41 & 44.99 & 65.57 & 48.27 \\
 & GCA~\cite{gca} & 70.57 & 50.11 & 47.72 & 64.23 & 57.76 \\
 & HarnessPro~\cite{harnesspro} & 69.16 & 57.69 & 55.67 & 63.23 & 61.05 \\
 & OpenGame~\cite{opengame} & 85.73 & 67.43 & 66.52 & 77.35 & 73.51 \\
 & \textbf{\method (Ours)} & \textbf{88.10} & \textbf{72.93} & \textbf{72.37} & \textbf{81.10} & \textbf{77.98} \\
\bottomrule
\end{tabular}
\caption{\textbf{Performance comparison on GameCraft-Bench.} DeepSeek-V4.1-Flash-1017 scores each dimension from 0 to 100. We report the mean across all 45 tasks. Following GameCraft-Bench~\cite{gamecraft}, we compute the overall score using the default weights for Core Mechanics (15\%), Content Depth (35\%), Functional Visuals (15\%), and Art and Presentation~(35\%).}
\label{tab:main}
\end{table*}

\subsection{Ablation Study}
\cref{tab:pr-retrieval} compares frame selection strategies under frozen initial router weights. Packing numbered candidate thumbnails into one crowded multi-image prompt performs far worse than simple uniform sampling due to resolution loss and cross-image position bias. Scoring each candidate independently through binary verification log-odds lifts recall across the board, and suppressing visual duplicates with single-frame marginal utility brings further gains. Adding ordered before-and-after pairs for transition checks and stratified timeline sampling for overview checks yields the strongest overall recall across all diagnostic views.

\cref{tab:pr-ttt} examines which parameters to train and when to begin online gradient updates during chronological query replay. Training a linear output head immediately after the first inspection degrades ranking calibration on early queries because feedback from a single scene is sparse and noisy. Training only internal MoE router gates without warmup preserves overall ranking stability, yet early queries still fluctuate before enough game-specific visual context accumulates.

Holding router weights fixed during a short warmup phase prevents narrow early scenes from skewing expert routing. Buffered router training steadily improves retrieval recall on subsequent checks of the same game, especially during mid-stage verification passes where recurring HUD widgets and visual cues dominate. Furthermore, combining margin ranking with binary cross-entropy calibration and pool-mean centering restrains global score drift across queries. Without score calibration in \cref{tab:pr-e2e-ablation}, upward score drift weakens early stopping, inflates the number of delivered frames per query, and drives up total token consumption while lowering final game quality.

\begin{figure*}[t]
  \centering
  \includegraphics[width=\textwidth]{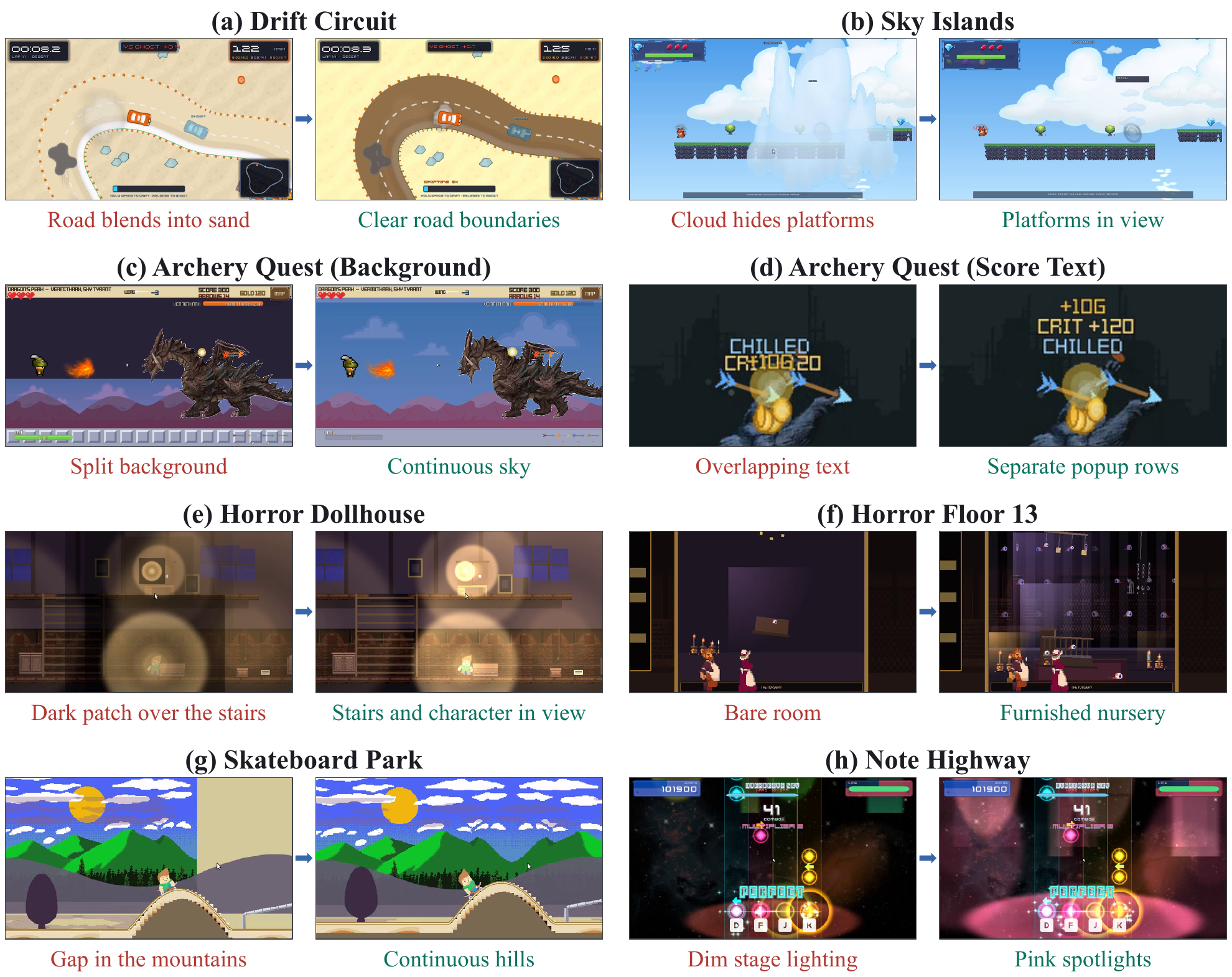}
  \caption{\textbf{Visual repairs across seven 2D games.} Each pair shows the same scene before (left) and after (right) repair by \rewire. Panels (c) and (d) show the background and combat feedback in Archery Quest.}
  \label{fig:cases}
\end{figure*}

\subsection{Case Study}
\cref{fig:pr-case} illustrates how view-matched scoring and duplicate filtering work together on Pirate Port Tycoon. During verification, the coding agent inspects a short gameplay window to check whether hiring a crew opens the recruitment modal, spawns a new ship in the harbor, and updates the fleet counter. Because the confirmation modal stays visible only briefly before the screen switches to the plunder map, uniform frame sampling lands before and after the dialog and misses the hiring event altogether.

Selecting the top-scoring candidates without duplicate filtering also falls short in a subtler way. Both frames captured while the modal is open receive high verification scores, so raw ranking returns two nearly identical views of the dialog without checking whether a ship actually appeared afterward. \playroute retains the clearer dialog frame, suppresses its near-identical neighbor, and pairs it with the subsequent harbor view confirming both the spawned ship and the updated fleet counter before stopping well below the frame cap.

\section{ReWire Experiments}
\label{sec:exp-rewire}

\subsection{Implementation Details}
Having evaluated single-round online router training, we next evaluate multi-round reward-guided topology optimization with \rewire across 45 tasks from GameCraft-Bench~\cite{gamecraft} over multiple foundation backbones and judge protocols, followed by 3D game creation. Every run performs online optimization strictly within each test task using the public task prompt and generated play trajectories, resetting all learned states between tasks.

\begin{table}[tb]
\centering\small
\setlength{\tabcolsep}{5pt}
\begin{tabular*}{\linewidth}{l@{\extracolsep{\fill}}cc}
\toprule
Construction variant & DeepSeek $\uparrow$ & Qwen $\uparrow$ \\
\midrule
w/o Revision & 82.70 & 73.23 \\
w/o Independent Reviewer & 82.97 & 74.91 \\
w/o Designer & 83.05 & 73.97 \\
\textbf{\method (Ours)} & \textbf{83.35} & \textbf{77.98} \\
\bottomrule
\end{tabular*}
\caption{\textbf{Ablation study on play-guided construction.} We examine the contribution of each component by removing it individually during game construction. The Builder skips the initial repair in ``w/o Revision'' and reviews its own game in ``w/o Independent Reviewer.''}
\label{tab:development}
\end{table}

We test two foundation LLMs, DeepSeek-V4.1-Flash-1017 and Qwen3.8-max, executing coding and harness sessions through a unified Claude Code agent interface. We compare \rewire against five baselines: Claude Code, RGC, GCA, HarnessPro, and OpenGame. For Claude Code, we run several rounds of self-refinement in a single conversation. RGC~\cite{rgc} reviews gameplay across iterations and selects among game versions, while GCA~\cite{gca} follows a fixed verification and repair process. HarnessPro~\cite{harnesspro} uses prompts and tools optimized offline on separate tasks. OpenGame~\cite{opengame} uses specialized skills for game coding. Baseline configurations and judging controls are detailed in \cref{app:controls}.

\begin{table*}[t]
\centering\small
\setlength{\tabcolsep}{3.5pt}
\begin{tabular*}{\textwidth}{@{\extracolsep{\fill}\hspace{\tabcolsep}}lcccccc}
\toprule
\multirow{2}{*}{Configuration} & \multicolumn{3}{c}{DeepSeek-V4.1-Flash-1017} & \multicolumn{3}{c}{Qwen3.8-max} \\
\cmidrule(r){2-4}\cmidrule(l){5-7}
 & Final $\uparrow$ & Trial $\uparrow$ & Adopt (\%) $\uparrow$ & Final $\uparrow$ & Trial $\uparrow$ & Adopt (\%) $\uparrow$ \\
\midrule
Starting game & 82.23 & -- & -- & 75.71 & -- & -- \\
Random graph on starting game & 81.28 & 82.87 & 13.33 & 76.93 & 76.54 & 15.56 \\
Revised graph on starting game & 82.80 & 83.00 & \textbf{15.56} & 77.10 & 76.90 & 22.22 \\
No reviewer-specific targets & 83.10 & 82.70 & 11.11 & 77.25 & 76.55 & 17.78 \\
\textbf{\method (Ours)} & \textbf{83.35} & \textbf{83.02} & 13.33 & \textbf{77.98} & \textbf{77.17} & \textbf{26.67} \\
\bottomrule
\end{tabular*}
\caption{\textbf{Ablation study on replay-rewarded graph optimization.} All variants share the same starting games and initial trial results. ``Final'' and ``Trial'' denote the average scores of the retained version and the third candidate, respectively. ``Adopt'' indicates the percentage of tasks for which we accept the third candidate. Dashes indicate that no third candidate was generated.}
\label{tab:training}
\end{table*}

We use DeepSeek-V4.1-Flash-1017 to score all methods in the main multi-round comparison. The judge scores each retained game on the four dimensions of the official GameCraft rubric, namely Core Mechanics, Content Depth, Functional Visuals, and Art and Presentation, subject to a build check. We report grading repeatability across runs in \cref{app:additional-results}.

\subsection{Main Results}
As shown in \cref{tab:main}, \rewire achieves the highest overall score and leads on all four evaluation dimensions with both backbones. Among the baselines, Claude Code performs best with DeepSeek, while OpenGame~\cite{opengame} performs best with Qwen. Interestingly, we observe a similar pattern in both settings. The strongest baseline achieves its highest score in Core Mechanics and its lowest score in Functional Visuals. This suggests that even when an agent implements the game mechanics well, players may still have difficulty interpreting the visual cues they need to act.

\begin{table}[tb]
\centering\small
\setlength{\tabcolsep}{5pt}
\begin{tabular*}{\linewidth}{l@{\extracolsep{\fill}}cc}
\toprule
Workflow variant & DeepSeek $\uparrow$ & Qwen $\uparrow$ \\
\midrule
Ordinary continuation & 81.72 & 75.12 \\
Fixed review graph & 81.51 & 75.29 \\
Uniform graph sampling & 83.09 & 75.69 \\
LLM revision (text-only) & 82.52 & 74.03 \\
LLM revision (report utility) & 82.54 & 73.52 \\
\textbf{\method (Ours)} & \textbf{83.35} & \textbf{77.98} \\
\bottomrule
\end{tabular*}
\caption{\textbf{Comparison of review workflows.} We run two rounds of review on the same starting games. The text-only variant omits gameplay frames, while the report utility variant uses only review reports to revise the graph. We use the \method scores from \cref{tab:main}.}
\label{tab:review}
\end{table}

On both backbones, \rewire achieves its largest gain over the strongest baseline in Functional Visuals. We attribute this improvement to the use of gameplay replays in the review process. For example, a car may respond correctly to steering commands even when the player has difficulty seeing where the road turns. By examining the rendered frames alongside the recorded inputs, the reviewers can distinguish a problem with road visibility from one with steering. As illustrated in \cref{fig:cases}, darkening the road in Drift Circuit makes the upcoming turn easier to see against the surrounding sand.

We further observe that \rewire achieves a larger overall gain on Qwen than on DeepSeek. On Qwen, the improvement over OpenGame in Content Depth is nearly as large as that in Functional Visuals. In a game with multiple stages, a player may complete every objective in one stage and still find the next one locked.

\begin{table}[tb]
\centering\small
\setlength{\tabcolsep}{4.5pt}
\begin{tabular*}{\linewidth}{l@{\extracolsep{\fill}}cc}
\toprule
Method & DeepSeek Judge $\uparrow$ & Qwen Judge $\uparrow$ \\
\midrule
\multicolumn{3}{l}{\textit{DeepSeek-V4.1-Flash-1017}} \\
Claude Code & 79.69 & 80.20 \\
Starting game & 82.23 & 82.15 \\
Random graph & 81.28 & 82.84 \\
\textbf{\method (Ours)} & \textbf{83.35} & \textbf{84.23} \\
\midrule
\multicolumn{3}{l}{\textit{Qwen3.8-max}} \\
Claude Code & 68.13 & 71.65 \\
Starting game & 75.71 & 81.01 \\
Random graph & 76.93 & 81.30 \\
\textbf{\method (Ours)} & \textbf{77.98} & \textbf{82.73} \\
\bottomrule
\end{tabular*}
\caption{\textbf{Cross-judge evaluation.} We group games by the LLM that generated them. DeepSeek and Qwen independently score the same gameplay frames using the GameCraft-Bench rubric.}
\label{tab:crossjudge}
\end{table}

By replaying the sequence of actions, the Progress reviewer can check whether the game registered the completion of the last objective. The Builder can then repair the transition and repeat the same actions to verify that the next stage opens. A single repair can thus give players access to an entire stage that the agent has already implemented.

\begin{figure*}[t]
  \centering
  \includegraphics[width=\textwidth]{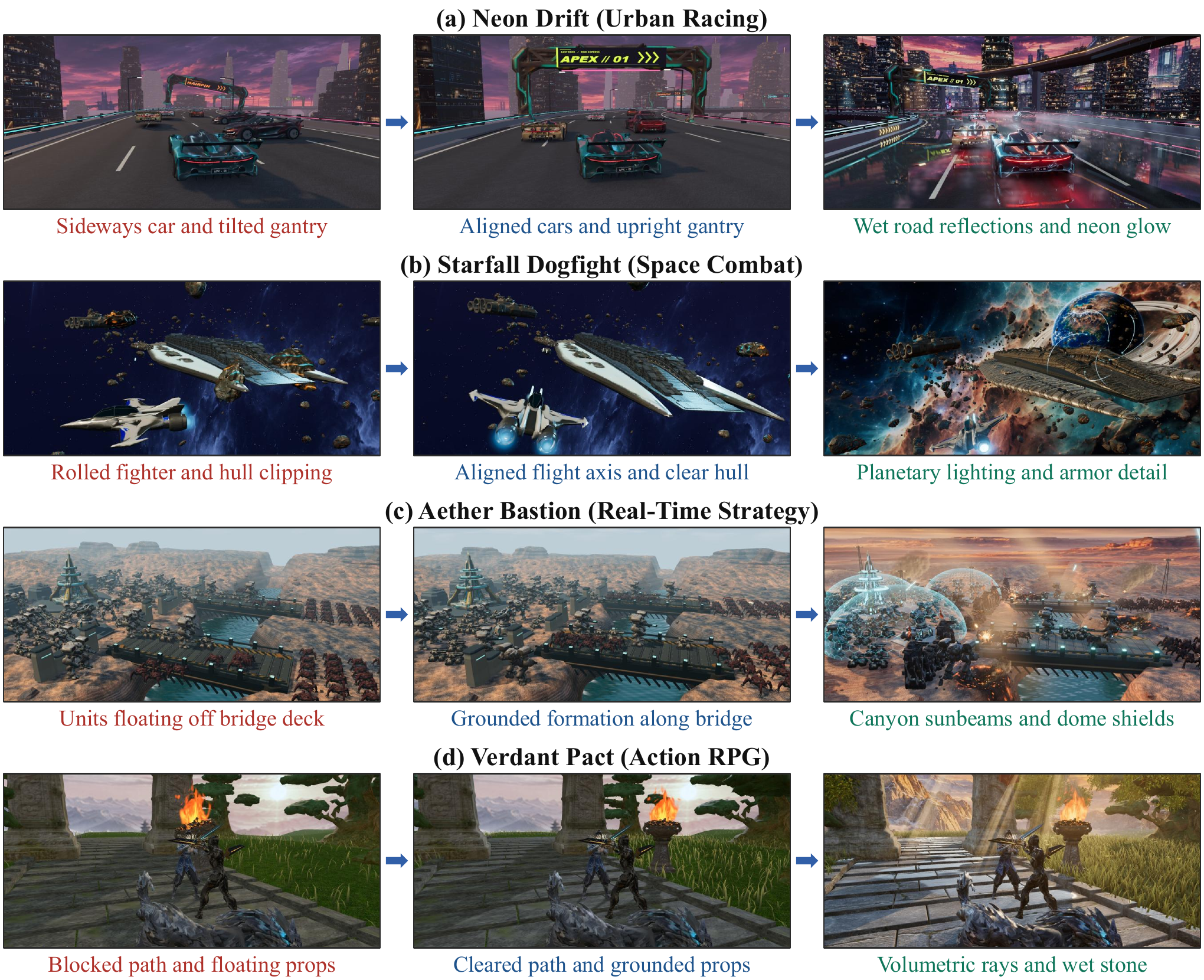}
  \caption{\textbf{Iterative test-time refinement on representative 3D game tasks.} Each row shows the starting 3D game (left), the intermediate version after spatial and gameplay repair (middle), and the final version after shader and lighting refinement (right) produced by \sys with GPT-6.2-Astra.}
  \label{fig:ood}
\end{figure*}

\subsection{Ablation Study}
The construction ablations in \cref{tab:development} show that the Designer and the independent Reviewer both improve the games produced by either backbone. The Designer gives the Builder a concrete gameplay goal, while the independent Reviewer tests the implementation against that goal. Skipping the initial repair causes the largest drop on both backbones, especially on Qwen. Acting on the first playtest gives later reviewers a stronger starting game and lets them spend their next round on features that depend on the basic mechanics.

We next compare the optimized graph with a randomly sampled graph by applying both to the same starting games. As shown in \cref{tab:training}, replay-rewarded graph optimization yields higher final scores on both backbones. We obtain further improvements by continuing from the version selected after the initial trials. By retaining successful edits, the Builder can focus on the remaining issues in the next round.

We further examine the role of the instructions assigned to each reviewer while keeping the revised graph connections fixed. Specifying which issues to check and which features to preserve increases the adoption rate and improves the final score on both backbones. These instructions help reviewers distinguish a feature that still needs repair from one that an earlier edit has already restored.

As shown in \cref{tab:review}, \rewire outperforms all other review workflows on both backbones. We further find that sampling a review graph uniformly at random for each game yields better results than using the same graph for all games. This suggests that different games benefit from different ways of sharing information among reviewers. By using the results of earlier repairs to decide which reports each reviewer receives, \rewire further improves upon uniform sampling, particularly on Qwen.

We also observe consistent gains over the variants that use text alone during review or rely solely on review reports for graph revision. A report describes the problem that prompted an edit. The replay reveals how the game responds after the edit, allowing the Reviser to direct the next review toward issues that still affect gameplay.

\subsection{Cross-Judge Evaluation}
To examine how the choice of judge affects the ranking of different methods, we ask DeepSeek and Qwen to score the same gameplay frames. As shown in \cref{tab:crossjudge}, \rewire consistently outperforms Claude Code and the random graph baseline across both judges and both backbones.

For games generated by DeepSeek, the two judges differ on whether a randomly sampled review graph improves upon the starting game. With \rewire, both judges give the refined games a higher average score than the starting games on each backbone. We extend this evaluation to two additional review workflows in \cref{tab:app-crossjudge}.

\subsection{Case Study}
We examine two visual defects in Archery Quest that require different checks. A direct comparison of the two images in \cref{fig:cases}(c) shows that the sky is continuous after repair. To reproduce the problem in panel (d), we replay a shot that earns a critical hit bonus. The bonus appears directly over the score, making both values difficult to read.

Simply hiding the bonus would also eliminate the overlap. This example illustrates why \rewire specifies both the issue to check and the feature to preserve. When we replay the same shot in the revised game, the bonus appears on a separate line between the score and the status message. The player can now read both values while still seeing the effect of the hit.

\subsection{Generalization to 3D Games}
\label{sec:3d-games}
The tasks in GameCraft-Bench rely on shared 2D asset packs, whereas building 3D games from scratch requires creating custom geometry, animations, and shaders alongside gameplay code. To test whether \sys generalizes beyond standard 2D benchmarks, we design additional 3D game tasks across diverse genres using GPT-6.2-Astra as the backbone paired with our automated 3D asset pipeline (\cref{sec:3d-pipeline}).

During construction, GPT-Image generates orthographic reference views, and RMBG-2.0~\cite{birefnet} performs soft-edge background removal and color spill cleanup. Hunyuan3D-2~\cite{hunyuan3d2} converts these clean views into delighted and textured 3D meshes. Animated units are then rigged via UniRig~\cite{unirig} and simplified through polygon reduction and baking in Blender 4.2 before the Builder applies custom GLSL volumetric and PBR shaders.

\cref{fig:ood} shows four representative examples, where realistic 3D assets alone do not yield a coherent scene on the first pass. Because a project still runs without crashes when models face the wrong axis or float above the ground, text logs cannot expose these spatial defects. In the first repair round, gameplay replays and local Python checks help reviewers correct vehicle alignment in Neon Drift and bridge pathfinding in Aether Bastion.

Once these spatial repairs pass replay comparisons, the Reviser marks them as features to preserve and directs the next review toward lighting and visual cues, guiding the Builder to refine surface reflections and volumetric effects without breaking 3D movement. Rather than feeding dense gameplay streams directly into costly frontier coding sessions across repeated blind retries, coupling lightweight local router training with topology optimization concentrates frontier compute on targeted repairs. Together with the nine-genre showcase in \cref{fig:teaser}, these results show that \sys is not tied to a fixed 2D engine or pre-made asset library, providing a token-efficient test-time training foundation for complex 3D interactive software.

\section{Conclusion}
\label{sec:conclusion}
In this report, we introduced \sys, an online test-time training framework for multimodal game creation. Moving beyond static prompt-driven pipelines, \sys couples gradient-based MoE router training in \playroute with replay-rewarded review graph optimization in \rewire alongside play-guided construction and automated 3D asset generation. Experiments across GameCraft-Bench, diagnostic retrieval logs, and 3D game tasks demonstrate clear gains in game quality, visual clarity, and token efficiency. This work shows that training both perceptual routing and diagnostic workflows online during gameplay provides an effective foundation for building reliable interactive software.

\section{Limitations}
\label{sec:limitations}
While \sys improves autonomous game creation across 2D and 3D tasks, two practical limitations remain. First, online router training in \playroute requires gradient access to internal MoE gating layers on a local model, introducing local GPU overhead and excluding closed API vision models. Second, although replay rewards reliably verify functional mechanics and visual clarity, assessing whether a generated game sustains long-term human enjoyment still requires extended human playtesting. Exploring lightweight routing distillation and human-in-the-loop co-design remains promising future work.

\FloatBarrier
\bibliographystyle{plainnat}
\bibliography{main}

\clearpage
\appendix
\addtocontents{toc}{\protect\setcounter{tocdepth}{1}}
\raggedbottom
\section{Task Suite and Environments}
\label{app:setting}

\subsection{GameCraft-Bench Tasks}
We evaluate both \playroute and \rewire on the 45 Godot game creation tasks from GameCraft-Bench~\cite{gamecraft}, following the balanced suite established by RGC~\cite{rgc} and HoH~\cite{hoh} with three tasks in each of 15 genres. \cref{tab:tasks} lists all 45 task identifiers. Each specification defines a complete interactive game in natural language, covering its core gameplay loop, named mechanics, progression states, visual feedback, and replay conventions. Agents deliver an executable Godot project containing scenes, scripts, assets, and deterministic input traces.

Different genres stress distinct visual and systemic interactions. For example, \texttt{cardgame-autobattler} couples shop management, board placement, automatic combat, tribal synergies, and player elimination, whereas \texttt{visualnovel-arcaneacademy} links training schedules to attribute growth, branching story choices, and multiple endings. Extracting a task-specific checklist $C$ of player-visible requirements preserves these genre-specific mechanics rather than imposing a fixed universal rubric.

\begin{table*}[t]
\centering\small
\setlength{\tabcolsep}{4pt}
\begin{tabular}{lp{0.26\linewidth}p{0.26\linewidth}p{0.26\linewidth}}
\toprule
Genre & Task 1 & Task 2 & Task 3 \\
\midrule
Card game & \texttt{cardgame-\allowbreak autobattler} & \texttt{cardgame-\allowbreak poker-\allowbreak roguelike} & \texttt{cardgame-\allowbreak spire-\allowbreak descent} \\
Horror & \texttt{horror-\allowbreak dollhouse} & \texttt{horror-\allowbreak floor-\allowbreak 13} & \texttt{horror-\allowbreak lighthouse} \\
Idle & \texttt{idle-\allowbreak ant-\allowbreak empire} & \texttt{idle-\allowbreak dungeon-\allowbreak guild} & \texttt{idle-\allowbreak factory-\allowbreak planet} \\
Open world & \texttt{openworld-\allowbreak airship-\allowbreak trader} & \texttt{openworld-\allowbreak bounty} & \texttt{openworld-\allowbreak sky-\allowbreak islands} \\
Platformer & \texttt{platformer-\allowbreak ivory-\allowbreak beats} & \texttt{platformer-\allowbreak momentum-\allowbreak lab} & \texttt{platformer-\allowbreak thunder-\allowbreak valkyrie} \\
Puzzle & \texttt{puzzle-\allowbreak circuit-\allowbreak wizard} & \texttt{puzzle-\allowbreak pipe-\allowbreak crisis} & \texttt{puzzle-\allowbreak sokoban-\allowbreak dungeon} \\
Racing & \texttt{racing-\allowbreak drift-\allowbreak circuit} & \texttt{racing-\allowbreak rocket-\allowbreak trials} & \texttt{racing-\allowbreak trick-\allowbreak runner} \\
Rhythm & \texttt{rhythm-\allowbreak beat-\allowbreak dungeon} & \texttt{rhythm-\allowbreak garden} & \texttt{rhythm-\allowbreak note-\allowbreak highway} \\
Roguelike & \texttt{roguelike-\allowbreak action-\allowbreak void-\allowbreak harvest} & \texttt{roguelike-\allowbreak breach-\allowbreak tactics} & \texttt{roguelike-\allowbreak dungeon-\allowbreak shop} \\
Shooter & \texttt{shooter-\allowbreak hotline-\allowbreak heist} & \texttt{shooter-\allowbreak void-\allowbreak patrol} & \texttt{shooter-\allowbreak wave-\allowbreak commander} \\
Simulation & \texttt{simulation-\allowbreak air-\allowbreak control} & \texttt{simulation-\allowbreak border-\allowbreak check} & \texttt{simulation-\allowbreak kitchen-\allowbreak rush} \\
Sports & \texttt{sports-\allowbreak archery-\allowbreak quest} & \texttt{sports-\allowbreak boxing-\allowbreak gym} & \texttt{sports-\allowbreak skateboard-\allowbreak park} \\
Strategy & \texttt{strategy-\allowbreak chess-\allowbreak variant} & \texttt{strategy-\allowbreak spell-\allowbreak tactics} & \texttt{strategy-\allowbreak towerdefense} \\
Tycoon & \texttt{tycoon-\allowbreak pirate-\allowbreak port} & \texttt{tycoon-\allowbreak space-\allowbreak colony} & \texttt{tycoon-\allowbreak wildhaven} \\
Visual novel & \texttt{visualnovel-\allowbreak arcaneacademy} & \texttt{visualnovel-\allowbreak detective-\allowbreak noir} & \texttt{visualnovel-\allowbreak time-\allowbreak paradox} \\
\bottomrule
\end{tabular}
\caption{\textbf{Complete GameCraft-Bench task suite.} Each row lists the three task identifiers evaluated in each of the 15 game genres.}
\label{tab:tasks}
\end{table*}

\subsection{Execution Environments}
In our 2D benchmark experiments, foundation coding models include DeepSeek-V4.1-Flash (and DeepSeek-V4.1-Flash-1017) and Qwen3.8-max. Game design, local harness editing, and project coding execute through the Claude Code agent interface, while structured review, outcome-guided graph revision, and replay comparison calls query the corresponding frozen backbone via JSON schemas with maximum reasoning effort. Foundation coding model weights remain frozen throughout all runs.

The 2D execution runtime uses Godot 4.6.2, Python, Xvfb, xdotool, and FFmpeg. Coding sessions inspect and edit project files, invoke local shell helpers, replay keyboard and mouse events in a headless $1280\times720$ viewport, and inspect rendered PNG frames. All evaluated local methods share the same replay helpers and public Kenney and OpenGameArt asset packs.

For the 3D generalization tasks in \cref{sec:3d-games}, we use GPT-6.2-Astra as the backbone in a browser-based 3D WebGL runtime. Within the automated 3D asset pipeline (\cref{sec:3d-pipeline}), Hunyuan3D-2~\cite{hunyuan3d2} executes \texttt{hunyuan3d-\allowbreak dit-\allowbreak v2-0-\allowbreak turbo} for geometry generation, \texttt{hunyuan3d-\allowbreak delight-\allowbreak v2-0} for delighting, and \texttt{hunyuan3d-\allowbreak paint-\allowbreak v2-0-\allowbreak turbo} for texture synthesis, paired with RMBG-2.0~\cite{birefnet}, UniRig~\cite{unirig}, and headless Blender 4.2 optimization scripts.

\section{PlayRoute Implementation Details}
\label{app:playroute-details}

\subsection{Selector Hyperparameters}
We instantiate the local selector in \playroute with open-source Qwen3.6-35B-A3B partitioned across two NVIDIA RTX A6000 48GB GPUs, keeping all linear MoE router gates $\phi$ in 32-bit floating point for online gradient training. \cref{tab:app-pr-hyper} summarizes the default prescreening, delivery, and online router training hyperparameters. Candidate prescreening retains at most $M = 24$ target frames per query by combining $M/2$ uniform temporal anchors with per-bin peaks of maximum pixel change across an $8\times8$ regional grid on $320\times176$ images and 0.25-weighted scene novelty on $32\times18$ RGB thumbnails. Thumbnail visual similarity uses decay $\gamma = 5.0$ on those $32\times18$ RGB images.

\begin{table}[t]
\centering\small
\setlength{\tabcolsep}{4pt}
\begin{tabular}{p{0.52\linewidth}p{0.40\linewidth}}
\toprule
Hyperparameter & Value \\
\midrule
Local MoE selector backbone & Qwen3.6-35B-A3B (3B active) \\
Trainable router parameter ratio & 0.06\% (FP32 linear gates) \\
Prescreened pool cap $M$ & 24 target frames \\
Transition pair step $\delta$ & 1 step (0.25 seconds) \\
Thumbnail similarity decay $\gamma$ & 5.0 ($32\times18$ RGB) \\
Overlap penalty $\lambda$ and hard cap $\kappa$ & 0.45 and 0.97 \\
Early-stopping threshold $\tau$ & 0.55 ($k_{\min} = 1$, $k_{\max} = 6$) \\
Warmup inspections $W$ & 3 valid queries \\
Ranking margin $m$ and temperature $\beta$ & 1.0 and 2.0 \\
Calibration weight $\omega$ and L2 anchor $\eta$ & 0.35 and 0.50 \\
AdamW learning rate and trust radius $\rho$ & $5\times10^{-5}$ and 0.010 \\
\bottomrule
\end{tabular}
\caption{\textbf{Default configuration of \playroute in game creation runs.} All router parameters and task buffers reset to $\phi_0$ at the end of every task.}
\label{tab:app-pr-hyper}
\end{table}

Single-frame detail and overview scoring prompts present one full-resolution frame with its timestamp and ask for a strict \texttt{Yes} or \texttt{No} verification judgment. Transition scoring prompts present labeled before-and-after pairs $(f_{i-\delta}, f_i)$ separated by $\delta = 1$ dense step of 0.25 seconds. Stratified overview delivery weights min-max normalized relevance at 0.65 and normalized regional motion at 0.35 across $k_{\text{ov}} =\allowbreak \min(k_{\max},\allowbreak \max(3, k_{\min}))$ temporal strata.

In live game creation runs and the 114-query calibration replay, dynamic stopping applies pool-mean centering and pool-maximum normalization with $\lambda = 0.45$, $\kappa = 0.97$, $\tau = 0.55$, $k_{\min} = 1$, and default $k_{\max} = 6$ (up to an agent-requested cap of 8). Transition neighbor expansion attaches unseen immediate neighbors only for selected target frames whose regional motion reaches at least 0.015. Forward candidate scoring averages 2.04 seconds per query. On the 154-query static retrieval benchmark in \cref{tab:pr-retrieval}, all rows share identical per-query fixed budgets averaging 4.93 frames with fixed-budget MMR weight $\lambda_{\text{fix}} = 0.30$ so recall reflects ranking quality alone. Sweeping uncentered dynamic threshold $\tau \in \{0.4, 0.5, 0.6, 0.7\}$ at $\lambda = 0.30$ smoothly reduces mean delivered frames from 5.71 to 3.16 as recall moves from 0.3474 to 0.1954.

\subsection{Token Breakdown}
Calibrated router training uses warmup $W = 3$, mini-batch cap $|\mathcal{Q}| \le 4$, up to two positives and two hard negatives per buffered inspection, unit gradient norm clipping, AdamW learning rate $5\times10^{-5}$, and relative trust-region radius $\rho = 0.010$, averaging 18.8 seconds per router training step.

In the 20-game chronological replay ablation of \cref{tab:pr-ttt}, all variants evaluate under fixed per-query budgets with $\lambda_{\text{fix}} = 0.30$ and pure margin ranking loss $\mathcal{L}_{\text{rank}}$ ($\omega = 0$) to isolate parameter choice from dynamic stopping. The Residual Output Head baseline at $W = 1$ trains a 2,048-dimensional linear projection on frozen final hidden states with 2-query replay and AdamW weight decay 0.05. Sweeping learning rates across $\{10^{-3}, 3\times10^{-3}, 10^{-2}\}$ produces overall recalls of 0.2904, 0.2739, and 0.2754 and AUROC values of 0.5304, 0.5348, and 0.5074, so \cref{tab:pr-ttt} reports $10^{-3}$ as its strongest setting. Router Gates Only uses learning rate $1.5\times10^{-4}$ with $\eta = 0.25$ and $\rho = 0.025$ at $W = 1$, and $|\mathcal{Q}| \le 4$, $\eta = 0.30$, and $\rho = 0.020$ for buffered runs at $W \in \{2, 3\}$.

Across the 45 GameCraft-Bench tasks in \cref{tab:pr-e2e-ablation}, \playroute and the selector and calibration ablations share an identical initial build and playtest prefix consuming 64.9M coding-agent call tokens per task. Coding-agent call tokens sum completed stage-turn contexts, whereas multimodal verification token traffic counts all wire-level API request tokens across post-playtest verification and repair, including tool-call retries and context compaction turns. During post-playtest verification and repair, \playroute consumes 62.8M call tokens and 66.7M verification traffic tokens per task with a task median score of 85.72 and 0.82 mean repair passes. By comparison, removing the local selector consumes 72.3M call tokens and 83.7M verification traffic tokens, while removing score calibration consumes 93.7M post-playtest call tokens. Within acceptance verification alone, local selection reduces coding-agent call tokens by 27.5\% from 38.6M to 27.9M.

\section{ReWire Implementation Details}
\label{app:implementation}

\subsection{Construction Protocol}
During Stage I construction (\cref{sec:construction}), the Designer writes a concise specification block of 150 to 350 words listing up to three implementation priorities, visual completion criteria, and preservation targets within a structured development document. The Builder implements the game and supplies deterministic input traces. An independent Reviewer replays these traces, inspects rendered frames alongside build logs and source code, and returns a six-field JSON report containing \texttt{status}, \texttt{repair\_required}, \texttt{acceptance\_checklist}, \texttt{mismatches}, \texttt{evidence}, and \texttt{recommendation}. Construction terminates when \texttt{status} is \texttt{pass} and \texttt{repair\_required} is \texttt{false}, or after two in-context repair passes, yielding the starting game $g_0$.

\subsection{Graph Serialization}
An attributed review graph $G = (V, E, \Phi)$ in \rewire is serialized as an ordered list of $m$ node tuples $(o_k, m_k, \mathcal{F}_k, \mathcal{P}_k)$:
\begin{itemize}
  \item $o_k$ is chosen without replacement from the six operations (\texttt{Visual}, \texttt{Controls}, \texttt{Progress}, \texttt{Runtime}, \texttt{Cross-check}, and \texttt{Merge}).
  \item $m_k \in \{1, \dots, 2^k - 1\}$ is a nonzero parent bitmask where bit 0 indicates an incoming edge from the input root supplying the evidence packet and bit $j$ ($1 \le j < k$) indicates an incoming report edge from upstream reviewer node $j$.
  \item $\mathcal{F}_k \subseteq C$ lists requirement IDs that reviewer $k$ examines in depth, defaulting to $C$ when empty in initial graphs.
  \item $\mathcal{P}_k \subseteq C$ lists requirement IDs of verified working features that must remain intact after repair, defaulting to $\emptyset$ in initial graphs.
\end{itemize}
Because $m_k < 2^k$ references only the input root and earlier nodes, every valid tuple sequence defines an acyclic graph with deterministic topological execution order. Both initial probe graphs start with $\mathcal{F}_k = C$ and $\mathcal{P}_k = \emptyset$, using topologies $G_1 = [(\text{Visual}, 1),\allowbreak (\text{Controls}, 1),\allowbreak (\text{Cross-check}, 7)]$ and $G_2 = [(\text{Progress}, 1),\allowbreak (\text{Runtime}, 1),\allowbreak (\text{Cross-check}, 7)]$.

\subsection{Graph Revision Guards}
\cref{tab:app-reviser-io} lists the structured inputs and JSON output of the Reviser, and \cref{tab:app-revision-settings} summarizes the execution and validation guards. For the selected anchor version $g^* \in \{g_0, g_1, g_2\}$, a deterministic preprocessor reads the trial history $H$ from the two initial probes and extracts unresolved requirements and verified working features from dual-order replay outcomes before invoking the Reviser.

\begin{table}[t]
\centering\small
\setlength{\tabcolsep}{4pt}
\begin{tabular}{lp{0.68\linewidth}}
\toprule
Item & Description \\
\midrule
\multicolumn{2}{l}{\textit{Inputs to the Reviser}} \\
Task summary & Task prompt and requirement checklist $C$ \\
Selected game & Version ID ($g_0$, $g_1$, or $g_2$), project and trace summary in $E^*$, issues to check, and features to preserve \\
Trial history & Initial review graph topologies, repair plans, outcome rewards, per-requirement replay changes, observed regressions, and judge rationales \\
\midrule
\multicolumn{2}{l}{\textit{JSON output of the Reviser}} \\
\texttt{diagnosis} & Explanation of what improved, what remained unresolved, and what broke in the initial trials \\
\texttt{nodes} & One object per reviewer node in topological order with \texttt{op}, \texttt{parent\_mask}, \texttt{focus\_ids} ($\mathcal{F}_k$), and \texttt{preserve\_ids} ($\mathcal{P}_k$) \\
\bottomrule
\end{tabular}
\caption{\textbf{Structured inputs and output schema of the Reviser in \rewire.}}
\label{tab:app-reviser-io}
\end{table}

\begin{table}[t]
\centering\small
\setlength{\tabcolsep}{4pt}
\begin{tabular}{p{0.44\linewidth}p{0.48\linewidth}}
\toprule
Setting & Value \\
\midrule
Initial probe graphs & 2 complementary topologies \\
Outcome-revised trials & 1 recursive pass \\
Valid bitmask domain at node $k$ & $\{1, \dots, 2^k - 1\}$ \\
Anchor selection rule & Highest-reward candidate passing replay gate, or $g_0$ otherwise \\
Schema validation retries & Up to 2 retries \\
Fallback topology & Fixed 4-node cross-check \\
\bottomrule
\end{tabular}
\caption{\textbf{Configuration and deterministic guards for replay-rewarded review graph optimization.}}
\label{tab:app-revision-settings}
\end{table}

The validator checks that \texttt{nodes} is nonempty, operation names are distinct, masks satisfy $1 \le m_k \le 2^k - 1$ with $m_1 = 1$, and requirement IDs in \texttt{focus\_ids} and \texttt{preserve\_ids} belong to $C$. If schema validation fails after two error-guided retries, execution falls back to $[(\text{Visual}, 1),\allowbreak (\text{Controls}, 1),\allowbreak (\text{Progress}, 1),\allowbreak (\text{Cross-check}, 15)]$ populated with the extracted focus and preserve sets.

\subsection{Dual-Order Replays}
\label{app:evidence}
In multi-round \rewire experiments, the replay helper runs Godot inside Xvfb ($1280\times720$ logical viewport recorded at $854\times480$ and 30 FPS with a 90-second guard per trace) across up to 10 trace files. Packet assembly packages sampled gameplay PNG frames with explicit identifiers alongside input traces, GDScript excerpts, requirement IDs, and execution logs (\cref{tab:app-packet}).

\begin{table}[t]
\centering\small
\setlength{\tabcolsep}{4pt}
\begin{tabular}{lp{0.66\linewidth}}
\toprule
Component & Contents \\
\midrule
Prompt & Natural language game specification \\
Requirements & 6 to 16 player-visible checks $C$ with IDs \\
Frames & Sampled gameplay PNG frames with IDs \\
Traces & Up to 10 deterministic JSON input traces \\
Source & Up to 12 GDScript excerpts (max 22,000 chars) \\
Execution & Build status, completed trace count, and logs \\
\bottomrule
\end{tabular}
\caption{\textbf{Structure of the multimodal evidence packet supplied to the review graph.}}
\label{tab:app-packet}
\end{table}

The Harness Editor inspects the reference project in read-only mode and writes \texttt{bundle/\allowbreak harness.json} together with at least one standard-library Python helper under \texttt{bundle/tools/} verified to run cleanly with \texttt{-{}-help}. In an isolated session, the Builder edits a copy of the reference project to produce a candidate version. We replay both the candidate's updated traces and the reference version's original traces on an isolated copy of the candidate, and compare anonymous versions A and B across both presentation orders to compute $\Delta$ (\cref{eq:rw-change}).

\section{Baselines and Controls}
\label{app:controls}

\subsection{Baseline Configurations}
In \cref{tab:main}, \textbf{Claude Code} executes three consecutive development and self-refinement passes within a single coding conversation using the same engine and replay helpers. \textbf{HarnessPro} applies the \texttt{e1-medium} harness optimized offline on 20 separate GameCraft tasks prior to evaluation. DeepSeek-V4.1-Flash-1017 scores all methods in \cref{tab:main} under the official weighted rubric. For \textbf{RGC} and \textbf{GCA} with DeepSeek as the generation backbone, we report the mean across three grading runs.

\subsection{Ablation Controls}
In the construction study (\cref{tab:development}), \emph{w/o Designer} omits specification generation and codes directly from the task prompt, \emph{w/o Independent Reviewer} replaces external play review with Builder self-review under the same repair budget, and \emph{w/o Revision} returns the initial project prior to in-context playtest repair.

In the graph revision study (\cref{tab:training}), all variants share identical starting games $g_0$, checklists $C$, initial evidence packets, and trial history $H$ from the two initial probe graphs:
\begin{itemize}
  \item \emph{Random graph on $g_0$} samples an additional valid DAG from an unconditioned prior without reading $H$ and repairs directly from $g_0$.
  \item \emph{Revised graph on $g_0$} uses the Reviser and $H$ to generate $G'$, but applies the third repair to $g_0$ rather than the selected anchor $g^*$.
  \item \emph{No reviewer-specific targets} starts from $g^*$ and retains the revised graph edges in $G'$, while resetting node instructions to $\mathcal{F}_k = C$ and $\mathcal{P}_k = \emptyset$.
\end{itemize}

In the workflow comparison (\cref{tab:review}), \emph{Ordinary continuation} runs two extra coding and review passes without graph routing, \emph{Fixed review graph} executes parallel Visual, Controls, and Progress nodes, \emph{Uniform graph sampling} draws valid DAGs uniformly at random, \emph{LLM revision (text-only)} omits PNG frames from review and revision calls, and \emph{LLM revision (report utility)} updates the graph from report quality scores alone rather than replay outcomes:
\begin{equation}
  u = c + 0.5\min(1, s/4) + 0.2\min(1, f/3) - 0.08v,
  \label{eq:app-review-utility}
\end{equation}
over supported coverage $c$, severity-weighted findings $s$, cited frames $f$, and node count $v$.

\section{Additional Results}
\label{app:additional-results}

\subsection{Scoring Repeatability}
We replay and score the same retained games three times to examine judge variance. As shown in \cref{tab:app-repeats}, \rewire achieves the highest primary score on both backbones, matches the three-run mean of random graph sampling on Qwen, and stays within 0.04 points on DeepSeek while maintaining a clear margin over Claude Code and the fixed review graph across all runs.

\begin{table}[tb]
\centering\small
\setlength{\tabcolsep}{4pt}
\begin{tabular*}{\linewidth}{l@{\extracolsep{\fill}}cc}
\toprule
Method & Single $\uparrow$ & 3-run mean $\uparrow$ \\
\midrule
\multicolumn{3}{l}{\textit{DeepSeek-V4.1-Flash-1017}} \\
Claude Code & 79.69 & 79.58 \\
Fixed review graph & 81.51 & 81.66 \\
Random graph on $g_0$ & 81.28 & \textbf{83.42} \\
\textbf{\rewire (Ours)} & \textbf{83.35} & 83.38 \\
\midrule
\multicolumn{3}{l}{\textit{Qwen3.8-max}} \\
Claude Code & 68.13 & 68.13 \\
Fixed review graph & 75.29 & 75.44 \\
Random graph on $g_0$ & 76.93 & \textbf{77.35} \\
\textbf{\rewire (Ours)} & \textbf{77.98} & \textbf{77.35} \\
\bottomrule
\end{tabular*}
\caption{\textbf{Grading repeatability across repeated evaluations of the same retained games.} ``Single'' denotes the primary evaluation score and ``3-run mean'' averages three independent replay and grading passes.}
\label{tab:app-repeats}
\end{table}

\subsection{Extended Cross-Judge Results}
\cref{tab:app-crossjudge} extends cross-judge evaluation to include the fixed review graph and graph revision driven by report utility alone. Incorporating replay feedback allows \rewire to outperform report-only revision across all four backbone-judge pairs, with particularly strong gains on Qwen-generated games and in both cross-model judging settings where the judge differs from the generator backbone.

\begin{table}[t]
\centering\small
\setlength{\tabcolsep}{3pt}
\begin{tabular*}{\linewidth}{l@{\extracolsep{\fill}}cc}
\toprule
Workflow & DeepSeek $\uparrow$ & Qwen $\uparrow$ \\
\midrule
\multicolumn{3}{l}{\textit{DeepSeek-V4.1-Flash-1017}} \\
Claude Code & 79.69 & 80.20 \\
Starting game ($g_0$) & 82.23 & 82.15 \\
Fixed review graph & 81.51 & 83.65 \\
LLM revision (report utility) & 82.54 & 84.15 \\
Random graph on $g_0$ & 81.28 & 82.84 \\
\textbf{\rewire (Ours)} & \textbf{83.35} & \textbf{84.23} \\
\midrule
\multicolumn{3}{l}{\textit{Qwen3.8-max}} \\
Claude Code & 68.13 & 71.65 \\
Starting game ($g_0$) & 75.71 & 81.01 \\
Fixed review graph & 75.29 & \textbf{82.73} \\
LLM revision (report utility) & 73.52 & 81.55 \\
Random graph on $g_0$ & 76.93 & 81.30 \\
\textbf{\rewire (Ours)} & \textbf{77.98} & \textbf{82.73} \\
\bottomrule
\end{tabular*}
\caption{\textbf{Extended cross-judge evaluation of review workflows.} Columns indicate the judge model used to score identical captured gameplay frames.}
\label{tab:app-crossjudge}
\end{table}

\section{Prompt Templates}
\label{app:prompts}
Below we provide the core verification and orchestration prompts used across Stage I construction, Stage II \playroute candidate scoring, and Stage III \rewire graph review, topology revision, local harness synthesis, and dual-order replay comparison.

\subsection{Candidate Verification Prompts}
\begin{visprompt}{PlayRoute binary candidate scoring}
\textbf{Detail / Overview view:} Inspect the timestamped gameplay frame below and determine whether it provides direct visual evidence answering the diagnostic query. Respond strictly with \texttt{Yes} or \texttt{No}.

\textbf{Transition view:} Inspect the ordered before-and-after gameplay frame pair $(f_{i-\delta}, f_i)$ below and determine whether the pair captures the state change requested by the diagnostic query. Respond strictly with \texttt{Yes} or \texttt{No}.

\visinput{diagnostic\_query}

\visinput{timestamped\_frame\_or\_ordered\_pair}
\end{visprompt}

\subsection{Construction Prompts}
\begin{visprompt}{Designer}
Prepare priorities for the game specification from the task description, evidence, and document scaffold. Return specification text only without editing or running game files.

Keep all requirements faithful to the task prompt. List at most three priorities, visible completion criteria, and verified behavior to preserve. Favor focused edits when revising an existing game version.

\visinput{task\_instruction}

\visinput{evidence\_packet}

\visinput{scaffold\_document}

Return a 150 to 350 word addition covering Priority Order, Preservation Gate, and Acceptance Gate.
\end{visprompt}

\begin{visprompt}{Independent Reviewer}
Assess the submitted game against the task instruction and specification. Form a checklist covering mechanics, content progression, visual presentation, and replay behavior. Identify the one or two highest-priority gaps and specify concrete repair targets for the current pass.

\visinput{task\_instruction}

\visinput{development\_document}

\visinput{media\_manifest}

Inspect rendered PNG frames, input traces, and source files. Keep \texttt{game/} read-only and run any active probes inside a separate working copy at \texttt{playtest\_game/}.
\end{visprompt}

\subsection{Graph Review Prompts}
\begin{visprompt}{Requirement list extraction}
Read the task description below and convert it into 6 to 16 concrete player-visible requirements covering the main gameplay loop, progression, visual presentation, and player feedback. Group closely related details into coherent items.

Return JSON with an \texttt{items} list, where each entry contains \texttt{id}, \texttt{requirement}, and \texttt{evidence\_test}.

\visinput{task\_instruction}
\end{visprompt}

\begin{table*}[t]
\centering\small
\setlength{\tabcolsep}{5pt}
\begin{tabular}{lp{0.83\textwidth}}
\toprule
Operation & Role instruction \\
\midrule
Controls & Inspect input traces, rendered outcomes, and scripts for responsive controls, scene transitions, pause or restart flows, and object interactions, distinguishing replay-verified behavior from static code reading. \\
Progress & Check whether progression stages, distinct states, resource economies, and win or loss endings are demonstrated in the captured traces, noting unverified states explicitly. \\
Runtime & Examine engine build logs, trace completion records, and runtime errors for functional failures or replay instability, citing exact execution records. \\
Cross-check & Check incoming reports against the available evidence and the features to preserve in $\mathcal{P}_k$. Flag contradictions, discard findings without supporting evidence, and describe how to reproduce confirmed defects. \\
Merge & Synthesize incoming findings into a concise, deduplicated priority report that separates unverified mechanics from confirmed defects while honoring $\mathcal{F}_k$ and $\mathcal{P}_k$. \\
\bottomrule
\end{tabular}
\caption{\textbf{Role instructions for the remaining five graph operations in \rewire.} All operations return the shared JSON review schema using only inputs routed by incoming edges and node directives $(\mathcal{F}_k, \mathcal{P}_k)$.}
\label{tab:app-review-prompts}
\end{table*}

\begin{visprompt}{Visual review operation}
Inspect the supplied rendered gameplay frames for clarity, scene composition, UI layout, and visual feedback. Link every supported observation or defect to requirement IDs and explicit frame identifiers. Focus on the requirements in $\mathcal{F}_k$ and check that the features in $\mathcal{P}_k$ still work.

\visinput{shared\_review\_schema}

Use only inputs delivered by the incoming graph edges and node directives below.

\visinput{requirement\_list}

\visinput{node\_focus\_and\_preservation\_directives}

\visinput{upstream\_reports}

\visinput{multimodal\_packet\_or\_task\_instruction}
\end{visprompt}

\begin{visprompt}{Shared review schema and sink verification}
Each operation returns JSON with three lists. \textbf{checks} contains \texttt{id}, \texttt{status} (\texttt{supported}, \texttt{issue}, or \texttt{unknown}), \texttt{evidence}, and \texttt{reason}. \textbf{findings} contains \texttt{check\_id}, \texttt{severity} (\texttt{high}, \texttt{medium}, or \texttt{low}), \texttt{description}, \texttt{evidence}, and \texttt{reproduce}. \textbf{recommendations} lists actionable repairs or probes.

An independent verification call then checks sink reports against the full multimodal packet, retaining only defects backed by valid frame, trace, or runtime identifiers.

\visinput{multimodal\_evidence\_packet}

\visinput{sink\_reports}
\end{visprompt}

\begin{visprompt}{Reviser}
Synthesize a revised attributed review DAG $G' = (V, E, \Phi)$ using distinct operations from \{\texttt{Visual}, \texttt{Controls}, \texttt{Progress}, \texttt{Runtime}, \texttt{Cross-check}, \texttt{Merge}\} to guide the next repair of the selected game version $g^*$.

Examine what changed in each of the two initial trials.
1. If an earlier edit caused material loss on working requirements, route upstream perceptual or structural findings into the corresponding verification operation (\texttt{Progress} or \texttt{Runtime}) before \texttt{Cross-check} or \texttt{Merge}, and include those IDs in \texttt{preserve\_ids}.
2. If the selected game version $g^*$ improved on the starting game, put the IDs of the remaining issues in \texttt{focus\_ids}. Put the IDs of requirements that improved in \texttt{preserve\_ids}.
3. Ensure every node $k \in \{1,\dots,m\}$ uses a valid nonzero parent bitmask $1 \le m_k \le 2^k - 1$ (bit 0 for the input node supplying $E^*$ and bit $j$ for the report from reviewer node $j$).

\visinput{task\_instruction\_and\_requirement\_list}

\visinput{selected\_game\_summary\_and\_\allowbreak{}feature\_sets}

\visinput{repair\_plans\_and\_replay\_results\_\allowbreak{}for\_both\_trials}

Return JSON with \texttt{diagnosis} and \texttt{nodes} (\texttt{op}, \texttt{parent\_mask}, \texttt{focus\_ids}, \texttt{preserve\_ids}).
\end{visprompt}

\subsection{Harness and Replay Prompts}
\begin{visprompt}{Focused repair plan}
Propose one focused improvement to the reference game version from its task prompt, rendered frames, and verified review report. Prioritize an unfulfilled or weak required gameplay or visual experience while preserving working scenes, assets, controls, and fragile features.

Return JSON with \texttt{target\_id}, \texttt{observed\_gap}, \texttt{change}, \texttt{verification}, and \texttt{preserve}.

\visinput{requirement\_list}

\visinput{multimodal\_evidence\_packet}

\visinput{verified\_review}
\end{visprompt}

\begin{visprompt}{Harness editor and candidate builder}
\textbf{Harness Editor:} Read the repair plan, evidence packet, rendered frames, and the read-only source code of the reference game. Produce \texttt{bundle/\allowbreak harness.json} with tailored developer instructions and at least one executable standard-library Python helper under \texttt{bundle/tools/} (validated with \texttt{-{}-help}) that inspects scene layout, assets, traces, or game state for the target repair.

\textbf{Candidate Builder:} Apply the repair plan and local helper tools to a clean copy of the reference game. Preserve existing working scenes, controls, progression, and art assets. Run input replays, inspect captured PNG frames, keep prior reference traces runnable, and add a trace demonstrating the repaired behavior.

\visinput{repair\_plan}

\visinput{local\_harness\_bundle}
\end{visprompt}

\begin{visprompt}{Replay comparison in both presentation orders}
Compare anonymous game versions A and B across every requirement in $C$ using replays of the candidate's updated input traces and the reference version's original traces. Judge rendered gameplay, feature completeness, visual clarity, and preservation of prior mechanics.

For each requirement, cite exact evidence IDs from both versions and return JSON with overall \texttt{preferred} and an \texttt{items} list containing \texttt{id}, \texttt{winner}, \texttt{material\_loss\_in}, \texttt{evidence\_A}, \texttt{evidence\_B}, and \texttt{reason}. Repeat the evaluation with labels A and B swapped.

\visinput{requirement\_list}

\visinput{replay\_packets\_for\_versions\_A\_and\_B}
\end{visprompt}

\end{document}